\documentclass[pdflatex,sn-nature]{sn-jnl}

\usepackage{graphicx}
\usepackage{pdfpages}
\usepackage{multirow}
\usepackage{amsmath,amssymb,amsfonts}
\usepackage{xcolor}
\usepackage{textcomp}
\usepackage{booktabs}
\usepackage{array}
\newcolumntype{L}[1]{>{\raggedright\arraybackslash}p{#1}}
\usepackage{siunitx}
\AtBeginDocument{%
  }

\newcommand{\osdfm}{OSDFM}

\begin{document}

\title[Foundation model for ocular surface image analysis]{A foundation model for label-efficient analysis of ocular surface images}

\author[1]{\fnm{Meilu} \sur{Zhu}}
\author[1]{\fnm{Zhiwei} \sur{Wang}}
\author[1]{\fnm{Yuxing} \sur{Li}}
\author[2]{\fnm{Axiu} \sur{Mao}}
\author[3]{\fnm{Pei} \sur{Mou}}
\author[4]{\fnm{Liang} \sur{Chen}}
\author[5]{\fnm{Shiyi} \sur{Tang}}
\author[6]{\fnm{Jian} \sur{Song}}
\author[3]{\fnm{Zhiyong} \sur{Liu}}
\author[3]{\fnm{Min} \sur{Liu}}
\author[1]{\fnm{Vincent} \sur{Tam}}
\author*[7]{\fnm{Allie} \sur{Lee}}\email{allieleehk@gmail.com}
\author*[1]{\fnm{Edmund Y.} \sur{Lam}}\email{elam@eee.hku.hk}
\affil[1]{\orgdiv{Department of Electrical and Computer Engineering}, \orgname{The University of Hong Kong}, \orgaddress{\city{Hong Kong}, \country{China}}}
\affil[2]{\orgdiv{Department of Infectious Diseases and Public Health}, \orgname{City University of Hong Kong}, \orgaddress{\city{Hong Kong}, \country{China}}}
\affil[3]{\orgdiv{Department of Ophthalmology}, \orgname{Shanghai Changzheng Hospital, Second Affiliated Hospital of Naval Medical University}, \orgaddress{\city{Shanghai}, \country{China}}}
\affil[4]{\orgdiv{Department of Ophthalmology}, \orgname{PLA Navy No. 971 Hospital}, \orgaddress{\city{Qingdao}, \country{China}}}
\affil[5]{\orgdiv{Department of Ophthalmology}, \orgname{Pudong Gongli Hospital, Shanghai University of Medicine \& Health Sciences}, \orgaddress{\city{Shanghai}, \country{China}}}
\affil[6]{\orgdiv{Department of Ophthalmology}, \orgname{No. 906 Hospital of People's Liberation Army}, \orgaddress{\city{Ningbo}, \country{China}}}
\affil[7]{\orgdiv{Department of Ophthalmology}, \orgname{The University of Hong Kong}, \orgaddress{\city{Hong Kong}, \country{China}}}

\abstract{Ocular surface diseases are diagnosed from heterogeneous images, but labelled data are scarce and most ophthalmic foundation models target the retina.
We continued the self-supervised pretraining of DINOv3 on \num{123703} ocular surface images from seven imaging domains and compared the resulting model, \osdfm{}, with 11 other foundation models on 23 tasks.
With frozen features, \osdfm{} ranks first among 12 models in linear probing and frozen segmentation.
With 10\% of the training labels, fine-tuned \osdfm{} reaches a mean area under the receiver operating characteristic curve of 0.805 versus 0.726 for DINOv3, and its frozen features retain 91\% of their discriminative performance under severe image degradation (DINOv3, 79\%).
In a reader study with six ophthalmologists, keratitis diagnostic accuracy is 57\% with and 46\% without model assistance.
Here, we show that \osdfm{} enables label-efficient and robust analysis of ocular surface images, matches the strongest models after full fine-tuning and assists ophthalmologists.
}


\maketitle

\section{Introduction}\label{sec:intro}
Diseases of the ocular surface, including infectious keratitis, dry eye and meibomian gland dysfunction, conjunctival disorders and ocular surface tumours, are frequent reasons for eye care visits, and infectious keratitis is a leading cause of corneal blindness worldwide \cite{stapleton2017dews,ung2019keratitis,brown2021fungal}.
Their diagnosis relies on images acquired with very different devices and protocols: slit-lamp photographs under diffuse, slit-beam or cobalt-blue illumination, fluorescein staining, infrared meibography, external eye photographs and, increasingly, smartphone images.
Deep learning models have reached specialist-level performance on individual tasks such as the aetiological diagnosis of keratitis \cite{kuo2020fungal,li2021keratitisai,redd2022keratitis}, meibomian gland segmentation and grading \cite{saha2022mgd1k} or anaemia screening from the palpebral conjunctiva \cite{dimauro2023anemia}, but each was typically trained for one task, one imaging modality and one centre, with labelled datasets of a few hundred to a few thousand images.
Expert annotation of ocular surface images is slow and costly, and for many conditions only small datasets will ever be available.

Foundation models pretrained with self-supervision on large unlabelled image collections can mitigate this problem, as they provide general-purpose representations that can be adapted to new tasks with few labels \cite{bommasani2021opportunities,moor2023foundation}.
In ophthalmology, RETFound \cite{zhou2023retfound} has shown the value of this approach for colour fundus photographs and optical coherence tomography, and VisionFM \cite{qiu2024visionfm} extended it to further modalities, including slit-lamp and external eye photographs, although retinal images formed most of its training data.
More recent ophthalmic foundation models add text supervision and, in some cases, further imaging modalities \cite{silvarodriguez2025flair,li2025visionunite,shi2025eyeclip}, but their training data also remain dominated by retinal images.
The only ocular surface foundation model we are aware of, OSPM \cite{ospm2025}, was pretrained on private ocular surface images from multiple devices and evaluated mainly on tumour classification.
At the same time, general-purpose self-supervised models trained on billions of natural images, such as DINOv2 \cite{oquab2024dinov2} and DINOv3 \cite{simeoni2025dinov3}, have become strong baselines for medical imaging in their own right \cite{baharoon2023dinov2}, and their training recipe underlies recent radiology and pathology foundation models \cite{perezgarcia2025raddino,chen2024uni}.
Whether domain-specific pretraining still adds value on top of such models, and under which conditions, is therefore an open and practical question for a field in which both data and labels are limited.

To address this question, we developed \osdfm{}, an ocular surface foundation model obtained by continuing the self-supervised pretraining of DINOv3 on \num{123703} curated ocular surface images from seven imaging domains, gathered mostly from public sources and audited for overlap with all evaluation data.
Pretraining consists of a low-resolution stage that accommodates the wide range of aspect ratios of ocular surface images and a high-resolution stage with Gram anchoring \cite{simeoni2025dinov3}. The resulting weights are then interpolated with those of DINOv3 to retain part of its general-purpose knowledge.
To evaluate the model, we assembled a benchmark of 23 tasks from 16 evaluation datasets (14 public and 2 in-house), including external-centre, cross-country and leave-one-centre-out test sets.
We compared \osdfm{} with 11 general-purpose, biomedical and ophthalmic models under linear probing, frozen-backbone segmentation and full fine-tuning, with one fixed recipe for every model.
We further studied label efficiency, robustness to image degradation, generalisation to external cohorts and the association of model outputs with clinical measurements.
Finally, we tested in a reader study whether the model's output helps ophthalmologists diagnose infectious keratitis and grade meibomian gland dropout.

Across these evaluations, \osdfm{} outperforms general-purpose, biomedical and ophthalmic foundation models when used with frozen features or few labels, matches the strongest models after full fine-tuning, and helps ophthalmologists diagnose infectious keratitis, although its errors can also mislead them.
With frozen features, it ranks first among 12 models in both linear probing and frozen-backbone segmentation.
With 10\% of the training labels, its fine-tuned mean area under the receiver operating characteristic curve (AUROC) over 10 classification tasks is 0.805, compared with 0.726 for DINOv3, and its frozen features retain more of their discriminative performance under severe image degradation.
In the reader study, model assistance increases the mean keratitis diagnostic accuracy of six ophthalmologists from 45.8\% to 57.2\% and the agreement of meibomian gland grading with the reference from a quadratic weighted kappa of 0.54 to 0.67, whereas incorrect suggestions lower the sensitivity for fungal keratitis from 50\% to 31\%.
Ablations indicate that the choice of initialisation and the diversity of pretraining sources matter more than individual design components and, at a fixed training budget, more than the amount of data.
These findings suggest that adapting a strong general-purpose model on curated, mostly public images is a practical route to label-efficient image analysis in specialties with limited data, and that clinical use requires safeguards against the propagation of model errors.
We release the model weights, code, redistributable pretraining images and benchmark splits.

\section{Results}\label{sec:results}
\subsection{\osdfm{} and the ocular surface benchmark}\label{sec:res-overview}

\begin{figure}[p]
\centering
\includegraphics[width=\textwidth,height=0.84\textheight,keepaspectratio]{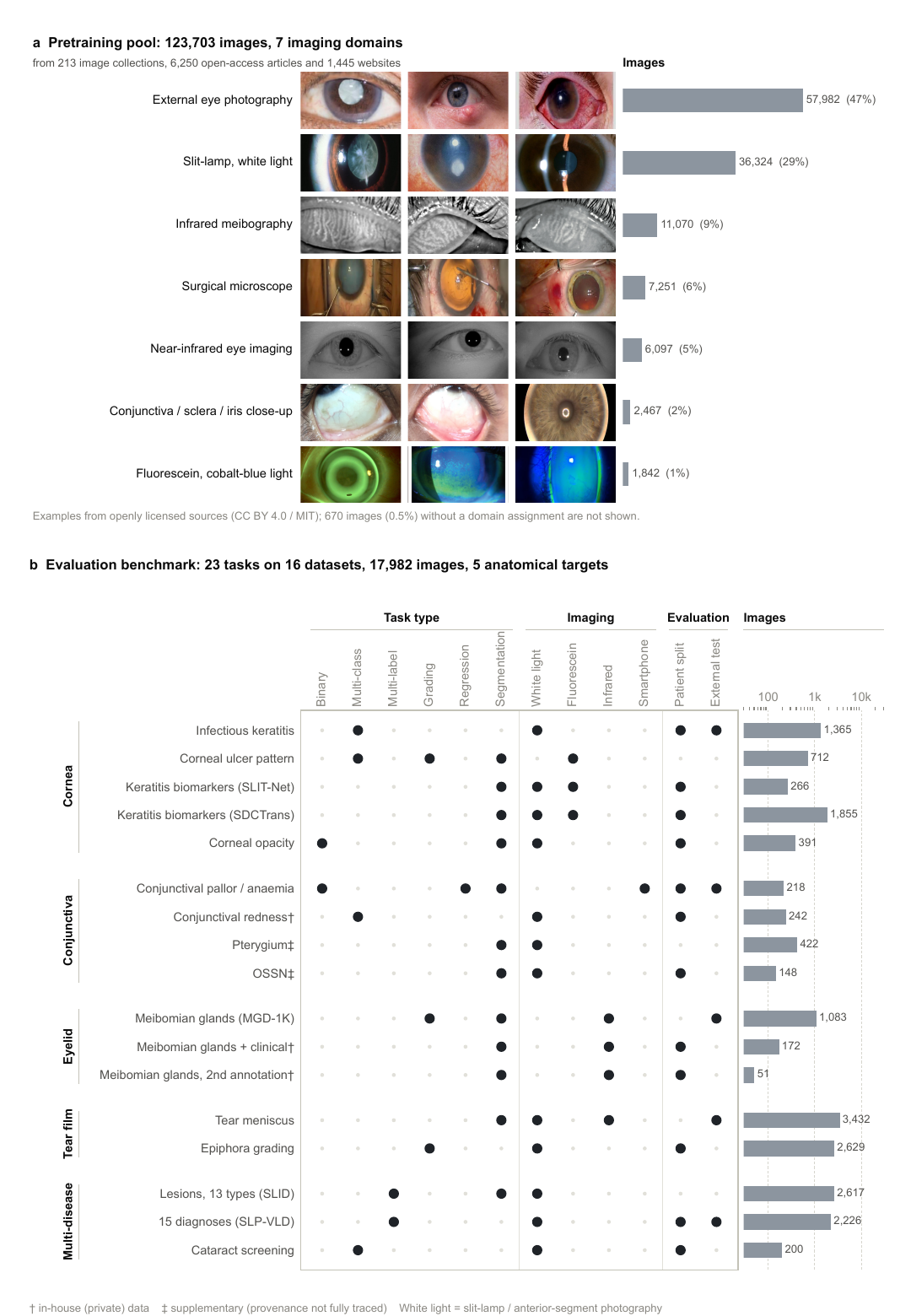}
\caption{\textbf{Pretraining data and evaluation benchmark.}
\textbf{a}, The pretraining pool by imaging domain, with three examples per domain (openly licensed sources only) and the number of images. The header counts the 213 source units of the pool other than IRIS-120K (Methods) as image collections, and the IRIS-120K images by the open-access articles and websites they came from.
\textbf{b}, The evaluation image sets by anatomical target, task type, imaging and evaluation design; filled circles mark the properties of each set and bars the number of images (log scale). The total in the panel title counts the 47 images shared by the two in-house meibography sets once. Daggers mark in-house data and double daggers supplementary sets whose provenance could not be fully traced.}
\label{fig:overview}
\end{figure}

\begin{figure}[t]
\centering
\includegraphics[width=\textwidth]{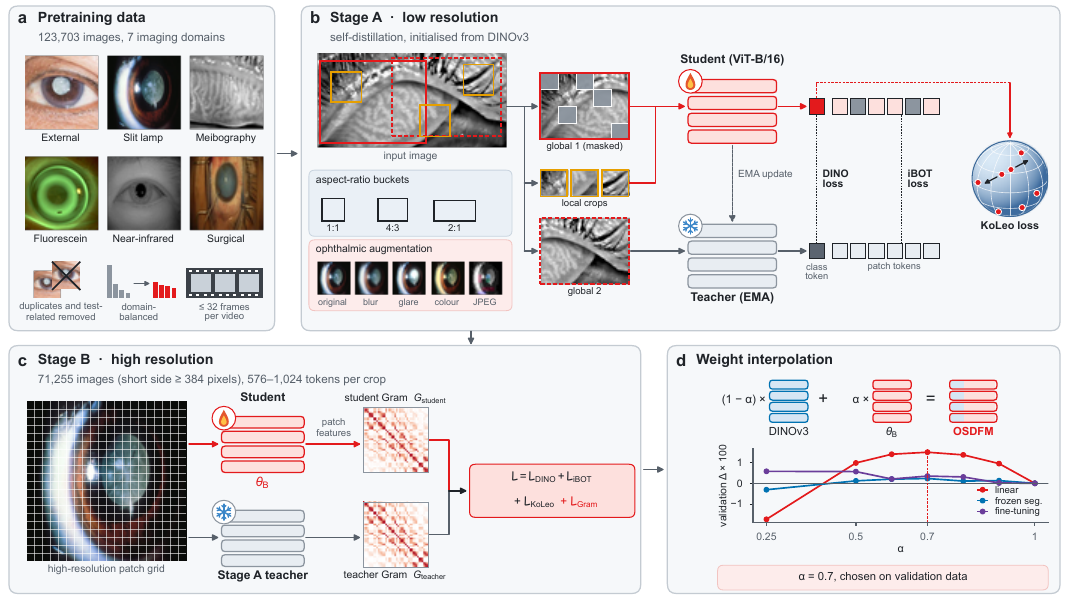}
\caption{\textbf{Pretraining of \osdfm{}.}
\textbf{a}, The pretraining pool (examples from openly licensed sources). Duplicates and every image related to the evaluation data were removed. Images were sampled with weights balanced across imaging domains, and the sampling weight of each video was capped at that of 32 frames.
\textbf{b}, Stage A continues the self-distillation of DINOv3 at low resolution. In each training step, all images come from one aspect-ratio bucket (1:1, 4:3 or 2:1; 128--256 tokens per global crop). After ophthalmic augmentation (examples beside the crops: blur, specular glare, colour (white balance) and JPEG compression), each image gives two global crops (red frames; solid, first; dashed, second) and eight local crops (orange frames; three shown), and each frame is repeated around the corresponding crop. Both global crops are passed to the teacher, an exponential moving average (EMA) of the student. The student receives the local crops and the global crops, half of the latter with block-masked patches (grey squares). The schematic shows one direction of the symmetric loss. The DINO loss matches the class tokens of student and teacher, and the iBOT loss their masked patch tokens. A KoLeo regulariser spreads the student class tokens of a batch (red points) over the unit feature sphere (globe) by pushing the closest pair apart (black arrows).
\textbf{c}, Stage B continues at high resolution (short side of at least 384 pixels). The stage B student, initialised from the stage A teacher, is trained with the stage A losses against its own EMA teacher ($\mathcal{L}_{\mathrm{DINO}}+\mathcal{L}_{\mathrm{iBOT}}+\mathcal{L}_{\mathrm{KoLeo}}$) plus a Gram anchoring loss ($\mathcal{L}_{\mathrm{Gram}}$) that keeps the patch-to-patch similarity (Gram) matrix of the student close to that of the frozen stage A teacher. $\theta_{\mathrm{B}}$ denotes the resulting stage B weights (those of its EMA teacher after epoch 20).
\textbf{d}, The final weights interpolate the stage B weights with DINOv3, $\theta=\alpha\,\theta_{\mathrm{B}}+(1-\alpha)\,\theta_{\mathrm{DINOv3}}$ with $\alpha=0.7$. Plot, change in the mean validation score over tasks (AUROC or Dice $\times$ 100) relative to $\alpha=1$ for each protocol. The chosen $\alpha$ (dashed line) had the best mean rank averaged over the three protocols; test sets were not used.
Flame, model updated by gradient descent; snowflake, model receiving no gradient (the EMA teacher in \textbf{b} and the frozen stage A teacher in \textbf{c}). Network blocks, tokens and Gram matrices are schematic.}
\label{fig:pipeline}
\end{figure}

We built a pretraining pool of \num{123703} ocular surface images from public datasets, open-access figures in the biomedical literature, web images and \num{7273} frames of our own meibography videos (Fig.~\ref{fig:overview}a; Methods).
The pool was cleaned by exact and near-duplicate removal and modality screening. All images of the evaluation datasets, together with their detected near-duplicates and copies, were excluded.
External eye photographs formed 47\% of the pool, slit-lamp images 29\%, meibography 9\%, surgical microscope frames 6\%, near-infrared images 5\%, close-ups 2\% and fluorescein-stained images 1\%.
Starting from the DINOv3 vision transformer (ViT-B/16) \cite{simeoni2025dinov3}, we continued self-supervised training in two stages (Fig.~\ref{fig:pipeline}).
Stage A (100 epochs) used low-resolution multi-scale crops grouped into aspect-ratio buckets, and stage B (20 epochs) continued at high resolution with Gram anchoring.
Finally, the stage B weights were linearly interpolated with the DINOv3 initialisation (70\% stage B, 30\% DINOv3), a ratio chosen on validation data only.
The resulting model is referred to as \osdfm{} throughout.

The benchmark comprises 23 tasks from 16 evaluation datasets, of which 14 are public and 2 are in-house (Fig.~\ref{fig:overview}b and Supplementary Tables~1 and~2).
Eleven are classification, multi-label or regression tasks and 12 are segmentation tasks.
Together they cover infectious keratitis, corneal ulcers, microbial keratitis biomarkers, cataract, epiphora, tear meniscus, meibomian glands, anaemia from the palpebral conjunctiva, pterygium, ocular surface squamous neoplasia (OSSN) and other anterior segment lesions.
Wherever possible we used official, patient-level or external splits.
These include an external centre for infectious keratitis, a cross-country split for anaemia (Italy to India), leave-one-centre-out evaluation for tear meniscus segmentation and an external paediatric cohort for meibography segmentation.
We compared \osdfm{} with 11 models (Methods).
The general-purpose models were a supervised ImageNet-21k model (Sup-IN21k) \cite{steiner2022augreg}, a masked autoencoder (MAE) pretrained on ImageNet-1k (MAE-IN1k) \cite{he2022mae}, CLIP \cite{radford2021clip}, DINOv2 \cite{oquab2024dinov2} and DINOv3 \cite{simeoni2025dinov3}.
BiomedCLIP \cite{zhang2023biomedclip} represented biomedical pretraining, and RETFound \cite{zhou2023retfound}, the slit-lamp and external-eye encoders of VisionFM \cite{qiu2024visionfm} and OSPM \cite{ospm2025} represented ophthalmic pretraining.
In addition, MAE-OSD is an MAE continued on the same pool with the same sampling as \osdfm{}, which helps to separate the effect of the data from that of the objective and initialisation.
All models were evaluated with the same protocols, input sizes and fine-tuning recipe, without per-model tuning.

\subsection{Performance with frozen and fine-tuned backbones}\label{sec:res-frozen}

\begin{figure}[p]
\centering
\includegraphics[width=\textwidth]{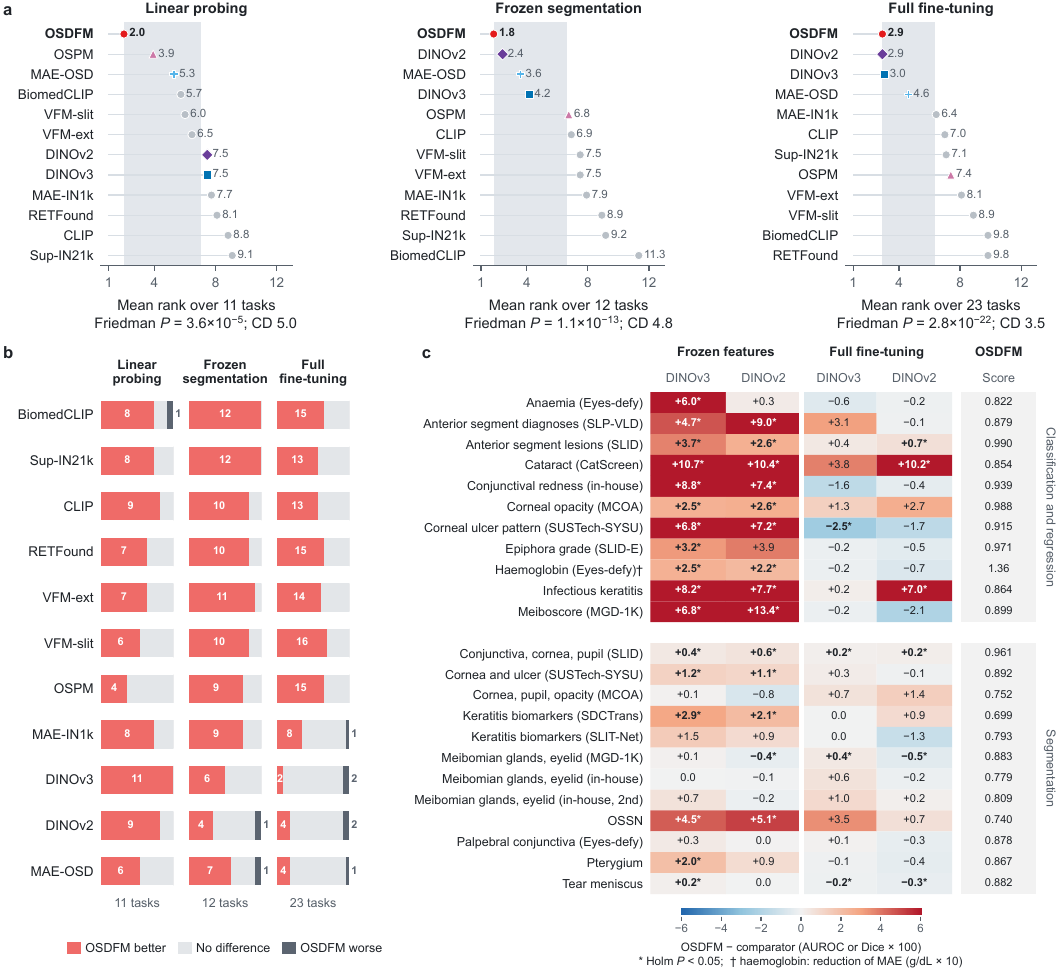}
\caption{\textbf{Benchmark results across 23 tasks and three evaluation protocols.} Model abbreviations as in Table~\ref{tab:overview}.
\textbf{a}, Mean rank of the 12 models across tasks (1 = best) for linear probing, frozen-backbone segmentation and full fine-tuning. The grey band spans the Nemenyi critical difference (CD) from the best model. The Friedman test $P$ value is given for each protocol.
\textbf{b}, Number of tasks on which \osdfm{} was significantly better (red), not significantly different (light grey) or significantly worse (dark grey) than each model (paired bootstrap, Holm correction within each protocol and comparator); numbers give the counts of tasks with significantly better and significantly worse results.
\textbf{c}, Per-task difference between \osdfm{} and DINOv3 or DINOv2, in AUROC or Dice points ($\dagger$, haemoglobin regression: reduction of the mean absolute error in g\,dL$^{-1}$ $\times$ 10). Frozen features are linear probing for classification and frozen segmentation for segmentation tasks. Red cells favour \osdfm{}, and asterisks and bold text mark differences significant after Holm correction. DINOv3 is the initialisation of \osdfm{}, and DINOv2 the comparison model with the best mean rank in frozen segmentation and full fine-tuning (panel a). The last column gives the test score of \osdfm{} after full fine-tuning (AUROC or Dice; haemoglobin, mean absolute error in g\,dL$^{-1}$).}
\label{fig:benchmark}
\end{figure}

With frozen features, \osdfm{} ranked first among the 12 models in both linear probing (mean rank 2.0) and frozen-backbone segmentation (mean rank 1.8; Fig.~\ref{fig:benchmark}a, Table~\ref{tab:overview} and Supplementary Tables~3--5), and after full fine-tuning it performed on par with the strongest general-purpose models (mean rank 2.9, shared with DINOv2).
In paired comparisons with Holm correction, it was significantly better than DINOv3 on all 11 linear-probing tasks and than DINOv2 on 9 of them, and significantly worse than either on none (Fig.~\ref{fig:benchmark}b,c; all $P$ values in Supplementary Data~1).
In frozen segmentation, \osdfm{} was not significantly worse than DINOv3 on any task.
It was significantly worse than DINOv2 only on MGD-1K meibography segmentation, by 0.4 Dice points (Holm-adjusted $P<10^{-5}$).
In linear probing, the largest AUROC gains over DINOv3 were for cataract, the in-house conjunctival redness dataset and infectious keratitis (8.2 to 10.7 AUROC points), and those over DINOv2 were for meiboscore grading, cataract and SLP-VLD (9.0 to 13.4 points).
In frozen segmentation, the largest gains were for OSSN (4.5 to 5.1 Dice points) and for the keratitis biomarkers of SDCTrans (2.1 to 2.9 Dice points).
RETFound, which was pretrained on another modality, ranked in the lower half with frozen features (mean ranks 8.1 and 8.9).
Among the models pretrained with masked image modelling, the generic MAE-IN1k also ranked low (7.7 and 7.9), consistent with the known weakness of MAE features without fine-tuning \cite{he2022mae}.
The ocular surface MAE models ranked higher: OSPM was second in linear probing and MAE-OSD third in both frozen protocols, suggesting that in-domain pretraining data partly compensates for this weakness.

After full fine-tuning, the differences between the strongest models became small.
\osdfm{} and DINOv2 had the same mean rank of 2.9, followed by DINOv3 (3.0), all within the critical difference of 3.5 (Fig.~\ref{fig:benchmark}a), and \osdfm{} ranked first on 8 of the 23 tasks.
It was significantly better than DINOv3 on 2 tasks and worse on 2, and better than DINOv2 on 4 and worse on 2 (Holm-adjusted $P<0.05$; all $P$ values in Supplementary Data~1).
Apart from corneal ulcer pattern classification ($-2.5$ AUROC points versus DINOv3), every significant deficit was at most 0.53 Dice points (MGD-1K meibography and tear meniscus segmentation).
Thus, when the whole network is trained on the full training set, the strongest general-purpose initialisations remain competitive.
The advantage of \osdfm{} therefore lies mainly in the frozen-feature setting described above and in the low-label setting described next.

\subsection{Label efficiency with limited training data}\label{sec:res-label}

\begin{figure}[p]
\centering
\includegraphics[width=\textwidth]{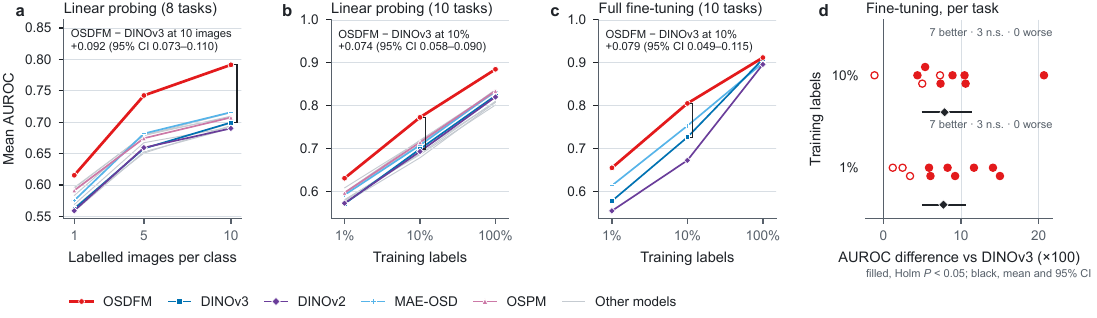}
\caption{\textbf{Label efficiency with limited training data.}
\textbf{a}, Mean AUROC of linear probes trained with 1, 5 or 10 labelled images per class (five random subsets each).
\textbf{b}, Linear probes trained with 1\%, 10\% or 100\% of the training labels.
\textbf{c}, Full fine-tuning with 1\%, 10\% or 100\% of the training labels (three random subsets each) for \osdfm{}, DINOv3, DINOv2 and MAE-OSD.
Coloured lines with symbols show \osdfm{} and four (\textbf{a}, \textbf{b}) or three (\textbf{c}) comparators, and thin grey lines the other models. Brackets and text give the mean difference between \osdfm{} and DINOv3 over tasks at the marked setting with its 95\% bootstrap confidence interval (tasks resampled, paired).
\textbf{d}, Per-task difference between \osdfm{} and DINOv3 after fine-tuning with 10\% or 1\% of the labels; each circle is one classification task (AUROC), and filled circles are significant after Holm correction (red, \osdfm{} better; dark grey, worse). The black diamond and line show the mean and 95\% bootstrap confidence interval over tasks.}
\label{fig:label}
\end{figure}

The advantage of \osdfm{} over the other models was largest when labels were scarce (Fig.~\ref{fig:label}).
In linear probing with 1, 5 or 10 labelled images per class, \osdfm{} achieved the highest mean AUROC in all three settings.
With 10 images per class, its mean AUROC over 8 tasks was 0.791, compared with 0.716 for the best other model (MAE-OSD) and 0.699 for DINOv3 (per task in Supplementary Fig.~1).
In full fine-tuning with 10\% of the training labels, \osdfm{} reached a mean AUROC of 0.805 over the 10 classification tasks, compared with 0.753 for MAE-OSD, 0.726 for DINOv3 and 0.672 for DINOv2.
With 1\% of the labels, the corresponding values were 0.655, 0.613, 0.577 and 0.554 (three random subsets each; Supplementary Fig.~2 and Supplementary Table~6).
Against DINOv3 and DINOv2, \osdfm{} was significantly better on 7 to 9 of the 10 classification tasks at both label fractions and significantly worse on none of the 11 tasks (the 10 classification tasks and haemoglobin regression; Holm-adjusted $P<0.05$; Fig.~\ref{fig:label}d and Supplementary Fig.~2).
Across the comparisons with MAE-OSD, DINOv3 and DINOv2, the only significant deficit concerned haemoglobin regression with 10\% of the labels, for which \osdfm{} was less accurate than MAE-OSD (mean absolute error 1.76 versus 1.58\,g\,dL$^{-1}$, Holm-adjusted $P<0.001$).
MAE-OSD, trained on the same data, also exceeded its generic counterpart MAE-IN1k in few-shot linear probing but remained below \osdfm{}.
This suggests that both the domain data and the initialisation from a strong self-distillation model contribute to the gain.

\subsection{Robustness to image degradation}\label{sec:res-robust}

\begin{figure}[p]
\centering
\includegraphics[width=\textwidth]{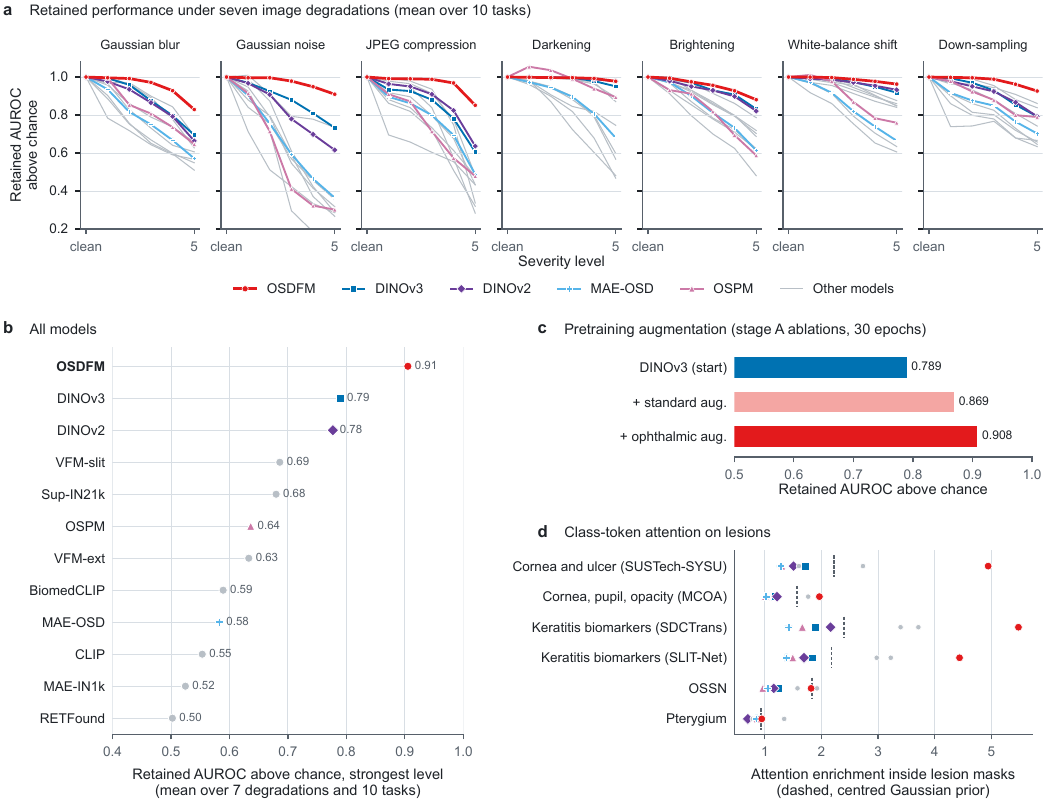}
\caption{\textbf{Robustness to image degradation and attention to lesions.}
\textbf{a}, Retained discriminative performance, $(\mathrm{AUROC}_{\text{degraded}}-0.5)/(\mathrm{AUROC}_{\text{clean}}-0.5)$, of linear probes trained on clean images, as a function of severity for seven corruptions (mean over 10 classification tasks).
\textbf{b}, Retained performance at the strongest severity, averaged over corruptions, for all models.
\textbf{c}, The same for DINOv3 and for two stage A ablations (30 epochs) pretrained with standard or ophthalmic augmentations, separating the contribution of the augmentations from that of continued pretraining.
\textbf{d}, Enrichment of the last-block class-token attention inside lesion masks for six segmentation tasks and seven models (coloured symbols as in \textbf{a}, grey symbols for the other models). The dashed line marks a centred Gaussian prior. Example attention maps are shown in Fig.~\ref{fig:qual}a.}
\label{fig:robust}
\end{figure}

Ocular surface images acquired in routine care, particularly with smartphones, are often blurred, noisy, over- or under-exposed or compressed.
We therefore trained linear probes on clean images and tested them on images degraded by seven corruption types at five severities (Methods).
At the highest severity, \osdfm{} retained on average 91\% of its clean discriminative performance (AUROC above chance) over 10 tasks, compared with 79\% for DINOv3, 78\% for DINOv2 and at most 69\% for the other models (Fig.~\ref{fig:robust}a,b and Supplementary Fig.~3).
Because our pretraining augmentations include blur, sensor noise, JPEG compression and brightness, gamma and white-balance changes, which overlap with the test corruptions, we repeated the analysis with the 30-epoch ablations.
The full configuration retained 90.8\% and the ablation with the standard DINOv2 augmentations 86.9\%, against 78.9\% for DINOv3 (Fig.~\ref{fig:robust}c).
In these 30-epoch runs, about one third of the gain over DINOv3 was therefore attributable to the ophthalmic augmentations and about two thirds to continued self-distillation on ocular surface images, although the standard augmentations also include blur and brightness changes.
MAE-OSD, pretrained on the same images but with a different objective, initialisation and augmentations, retained only 58.3\%.

\subsection{Class structure and attention in the frozen features}\label{sec:res-repr}

\begin{figure}[p]
\centering
\includegraphics[width=\textwidth]{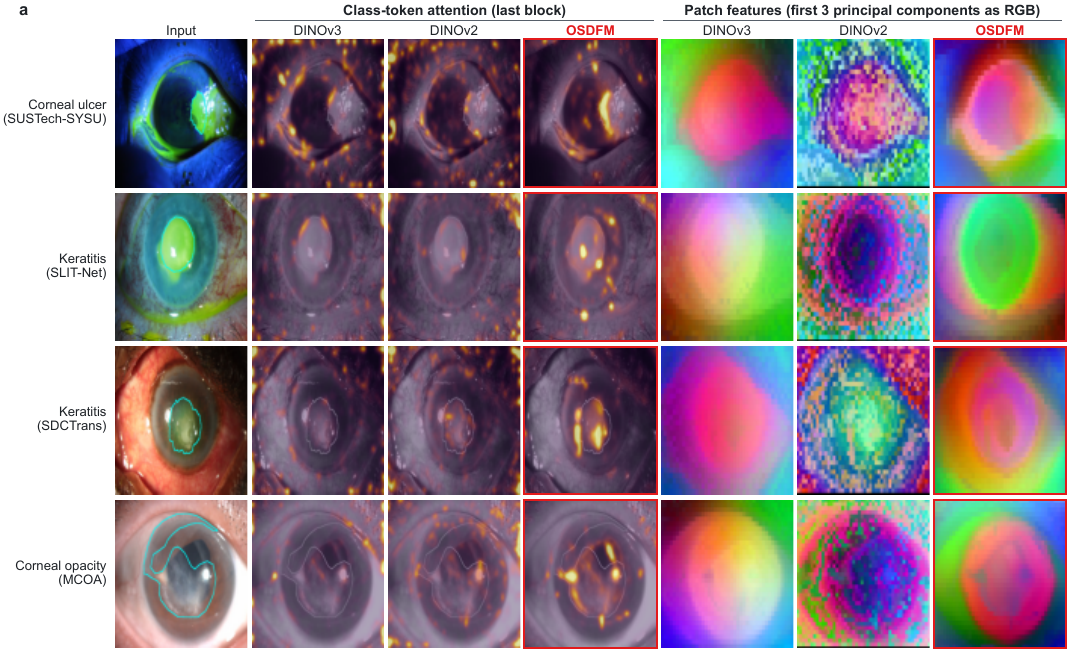}\\[2mm]
\includegraphics[width=\textwidth]{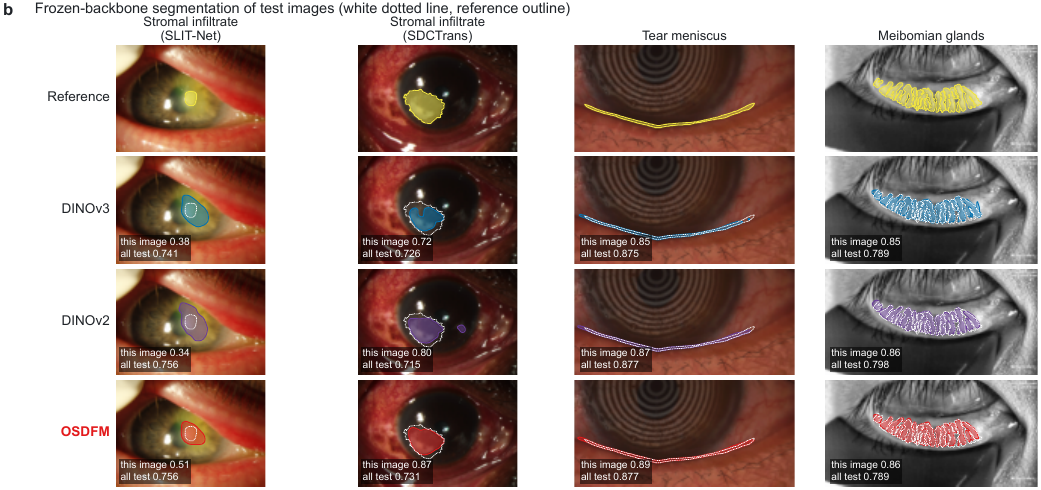}
\caption{\textbf{Attention and segmentation with frozen features.}
\textbf{a}, Public lesion-segmentation images (the first shown image of each task, fixed before inspection) with the reference lesion outline (cyan), the last-block class-token attention of DINOv3, DINOv2 and \osdfm{} (heat map over the greyscale image; smoothed with a Gaussian of 6 pixels and scaled per image, identical processing for all models), and the first three principal components of their patch features shown as RGB (computed per model over the shown images).
\textbf{b}, Frozen-backbone segmentation of one test image for each of four public tasks with lesions or thin structures (stromal infiltrate in SLIT-Net and SDCTrans, tear meniscus and meibomian glands; first fold, or the official split for MGD-1K): the reference mask (yellow) and the predictions of DINOv3, DINOv2 and \osdfm{} with the reference outline (white dotted line). Numbers give the Dice of the shown class on this image and over all test images of the task (folds pooled), the latter being the basis for comparison. Illustrative examples: of the first eight test images whose reference mask contains the class, the one with the largest Dice margin of \osdfm{} over the better of DINOv3 and DINOv2 is shown, so these images overstate the differences. Small lesions are enlarged around the reference mask, with the same window for every model. Not shown: corneal ulcer segmentation, because none of these eight images has an ulcer annotation, and the large anatomical regions of the anaemia and SLID sets.
Images of in-house data and of the pterygium and OSSN sets (provenance not fully traced) are not shown.}
\label{fig:qual}
\end{figure}

Among the seven models analysed, the attention enrichment within lesion masks was highest for \osdfm{} on four of the six segmentation tasks with lesion annotations (for corneal opacity by a negligible margin over VFM-slit) and highest for BiomedCLIP on the other two (OSSN and pterygium; Fig.~\ref{fig:robust}d, Fig.~\ref{fig:qual}a and Supplementary Data~1).
However, the pixel-level AUROC of the attention of \osdfm{} for the lesion masks was similar to or lower than that of a centred Gaussian prior (0.50 to 0.95 versus 0.52 to 0.95 across tasks), so we do not interpret these maps as lesion localisation.
Without any training on the labels, images with the same diagnosis or grade lay closer together in the feature space of \osdfm{} than in those of DINOv3 and DINOv2.
The balanced accuracy of a 10-nearest-neighbour classifier on the frozen class-token features was highest for \osdfm{} on all seven public classification tasks (Supplementary Fig.~4b).
For example, it was 0.49 for \osdfm{} versus 0.41 for DINOv3 and 0.38 for DINOv2 in infectious keratitis, and 0.64 versus 0.49 and 0.53 for corneal ulcer patterns.
The silhouette score of the labels was also highest for \osdfm{} on all seven tasks, although low in absolute terms for every model (below 0.17; Supplementary Fig.~4a).
All three models separated the six imaging domains of the pretraining pool shown in this analysis almost perfectly (balanced accuracy 0.97 to 0.99; Supplementary Fig.~4b), whereas the silhouette score of the imaging domains was lowest for \osdfm{} (0.19 versus 0.26 for DINOv3 and 0.23 for DINOv2; Supplementary Fig.~4a; t-SNE maps of all sets in Supplementary Fig.~5).
One possible explanation, which we did not test, is that continued pretraining spread the images of each domain according to their clinical content and thereby reduced the separation between domains relative to the spread within them.
The principal components of the \osdfm{} patch features delineated anatomical structures such as the cornea, limbus and lesion more smoothly than those of DINOv2 (Fig.~\ref{fig:qual}a).
Selected test images illustrate cases in which \osdfm{} segmented lesions more completely, such as small stromal infiltrates (Fig.~\ref{fig:qual}b).
Over all test images, however, the Dice of these structures differed by at most 0.016 between the three models, so these examples overstate the typical difference.

\subsection{Generalisation to external cohorts and clinical measurements}\label{sec:res-clinical}

\begin{figure}[p]
\centering
\includegraphics[width=\textwidth]{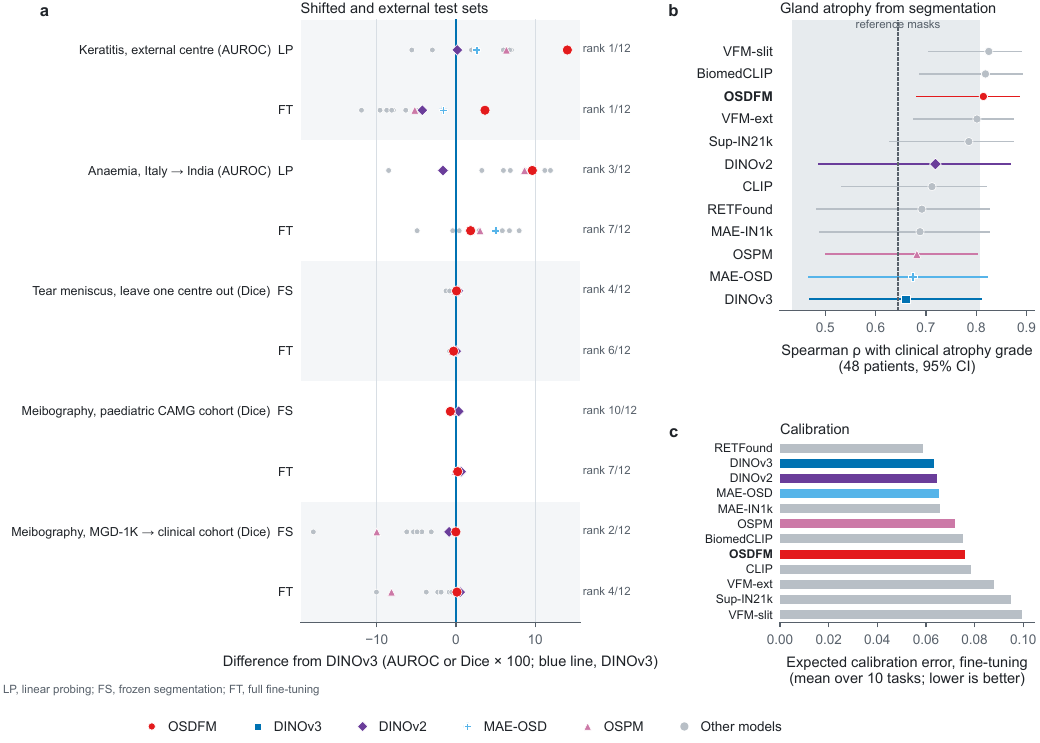}
\caption{\textbf{Generalisation to external cohorts and clinical measurements.}
\textbf{a}, Difference from DINOv3 on external and shifted test sets (AUROC or Dice points): the external keratitis centre, the Italy-to-India anaemia split, leave-one-centre-out tear meniscus segmentation (mean of five centres), the paediatric CAMG meibography cohort and an independent clinical meibography cohort for models trained on MGD-1K. The rank of \osdfm{} among the 12 models is given at the end of each row. LP, linear probing; FS, frozen segmentation; FT, full fine-tuning.
\textbf{b}, Spearman correlation between the gland atrophy ratio derived from the fine-tuned segmentation of each model and the clinically graded meibomian gland atrophy (48 patients; lines, 95\% bootstrap confidence intervals). The dashed line and grey band show the correlation and confidence interval obtained with the reference masks.
\textbf{c}, Expected calibration error after fine-tuning, averaged over the classification tasks.}
\label{fig:clinical}
\end{figure}

On the external keratitis centre (Zhejiang Eye Hospital; 943 images from 316 patients), \osdfm{} ranked first of the 12 models with both linear probing and fine-tuning (AUROC 0.78 and 0.81, versus 0.64 and 0.77 for DINOv3; Fig.~\ref{fig:clinical}a).
Under the other distribution shifts the results were mixed.
\osdfm{} ranked third with linear probing and seventh with fine-tuning on the Italy-to-India anaemia split.
In segmentation, it ranked fourth (frozen) and sixth (fine-tuned) on leave-one-centre-out tear meniscus segmentation, and tenth and seventh on the paediatric CAMG meibography cohort.
When models trained on MGD-1K were applied without adaptation to an independent clinical meibography cohort (\num{172} images from another centre and device), \osdfm{} ranked second (frozen) and fourth (fine-tuned).
In these segmentation transfers \osdfm{} was within 0.8 Dice points of DINOv3, so the rankings reflect small differences.
Clinical grading was available for 48 patients of this cohort. For every model, the gland atrophy ratio derived from the fine-tuned segmentation correlated with the clinically graded meibomian gland atrophy (Spearman $\rho$ 0.66 to 0.83 across models; \osdfm{} 0.81, 95\% confidence interval (CI) 0.68 to 0.89; Fig.~\ref{fig:clinical}b).
These correlations were at least as strong as that of the ratio computed from the reference masks ($\rho=0.64$, 95\% CI 0.43 to 0.81), and the confidence intervals of the models overlapped.
This result supports the clinical validity of automated gland segmentation in general rather than an advantage specific to \osdfm{}.
After fine-tuning, the calibration of \osdfm{} lay in the lower half of the 12 models, with a mean expected calibration error over 10 tasks of 0.076 (eighth, range 0.059 to 0.100; Fig.~\ref{fig:clinical}c and Supplementary Fig.~6).
In subgroup analyses by sex, age and country, the confidence intervals of the subgroups overlapped for most tasks.
The exception was anaemia detection in patients aged 60 years or older, for which \osdfm{} was weaker than DINOv3, DINOv2 and MAE-OSD (AUROC 0.64 versus 0.66 to 0.75, 33 patients), with widely overlapping confidence intervals (Supplementary Fig.~7).

\subsection{Ophthalmologist performance with and without \osdfm{}}\label{sec:res-reader}

\begin{figure}[p]
\centering
\includegraphics[width=\textwidth]{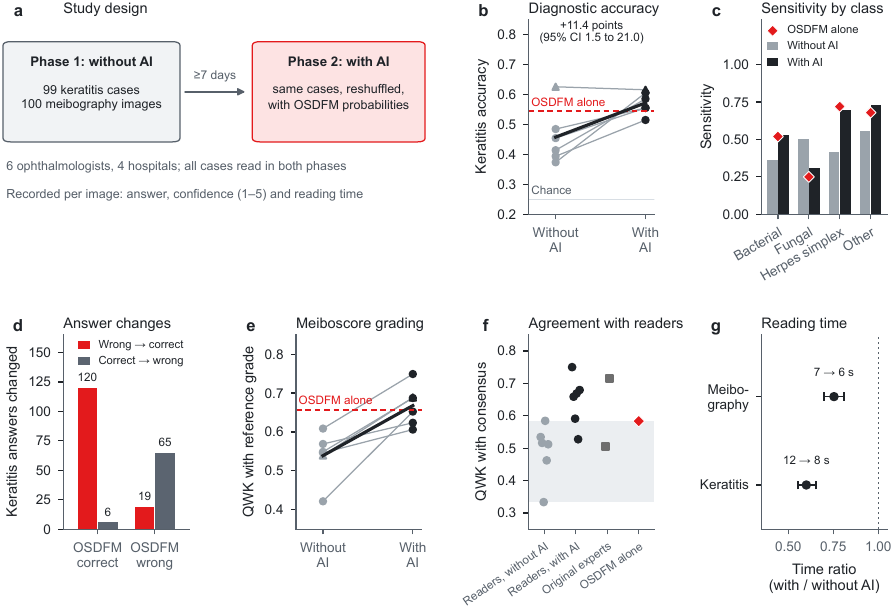}
\caption{\textbf{Ophthalmologist performance with and without \osdfm{}.}
\textbf{a}, Fully crossed design: six ophthalmologists read 99 keratitis cases from the external centre (bacterial, fungal or herpes simplex keratitis, or other corneal disease) and 100 MGD-1K meibography images (meiboscore 0--3), first without AI and, after at least 7 days, again with the class probabilities of \osdfm{}, with the cases renamed and reshuffled.
\textbf{b}, Keratitis accuracy of each reader without and with AI (grey lines; triangle, the cornea or ocular surface specialist) and the mean of the readers (black line), with the 95\% confidence interval of the mean difference from a two-way bootstrap over readers and cases. The red dashed line shows \osdfm{} alone and the grey line chance level.
\textbf{c}, Sensitivity for each keratitis class, averaged over readers, without and with AI; red diamonds, \osdfm{} alone.
\textbf{d}, Keratitis answers changed between the two readings, separately for cases on which \osdfm{} was correct or wrong (all readers pooled).
\textbf{e}, Agreement of each reader's meiboscore with the reference grade (quadratic weighted kappa, QWK) without and with AI, as in \textbf{b}.
\textbf{f}, Agreement with the leave-one-out consensus of the other readers for the unaided readers, the aided readers, the two original MGD-1K experts and \osdfm{} alone; the grey band spans the unaided readers.
\textbf{g}, Ratio of the reading time per image with and without AI from a linear mixed model of log time (points, estimate; lines, 95\% confidence interval), with the median reading times. The aided reading was always the second reading of the same cases.}
\label{fig:reader}
\end{figure}

All six ophthalmologists (two with fewer than 5 years of experience and one cornea or ocular surface specialist) completed both phases, with a median interval of 7.9 days between them (range 7.0 to 14.3).
They read 99 keratitis cases from the external centre and 100 meibography images, first without and then with the class probabilities of \osdfm{} (Fig.~\ref{fig:reader}a and Supplementary Table~7).
On its own, \osdfm{} diagnosed 54.5\% of the keratitis cases correctly (chance level 25\%), with a sensitivity of 13 of 25 for bacterial, 6 of 24 for fungal, 18 of 25 for herpes simplex keratitis and 17 of 25 for other corneal diseases.
It agreed exactly with the reference meiboscore on 71.0\% of the meibography images (quadratic weighted kappa 0.66).
Without AI, the mean keratitis accuracy of the readers was 45.8\% (range 37.4 to 62.6\%), and with AI it was 57.2\% (range 51.5 to 61.6\%), slightly higher than that of \osdfm{} alone.
The difference was 11.4 percentage points (95\% CI 1.5 to 21.0, two-way bootstrap; odds ratio 1.93, 95\% CI 1.59 to 2.34, $P<0.001$, logistic mixed model).
Because the variational fit of the mixed model can understate uncertainty, the Obuchowski--Rockette analysis, which gave the same difference with $P = 0.023$, is the more conservative test.
Five of the six readers improved, by 7.1 to 23.2 percentage points (exact sign-flip test $P = 0.063$, the smallest attainable value with six readers being 0.031).
The reader who did not improve was the cornea specialist, who had the highest accuracy without AI (62.6\% without and 61.6\% with AI; Fig.~\ref{fig:reader}b).
The gain was similar for readers with fewer than 5 years (11.1 percentage points, two readers) and with 5 to 10 years of experience (11.6, four readers).
With AI, the sensitivity of the readers rose for bacterial (from 36.0\% to 53.3\%), herpes simplex (41.3\% to 70.0\%) and other corneal diseases (56.0\% to 73.3\%) but fell for fungal keratitis, from 50.0\% to 31.3\%, towards the 25.0\% of \osdfm{} (Fig.~\ref{fig:reader}c).
When the AI was correct, readers changed 120 wrong answers to correct ones and 6 correct answers to wrong ones. When the AI was wrong, the corresponding numbers were 19 and 65; thus, 65 of the 96 answers that had been correct without AI became wrong (Fig.~\ref{fig:reader}d).
For meibography grading, agreement with the reference rose from a mean quadratic weighted kappa of 0.54 (range 0.42 to 0.61) to 0.67 (0.61 to 0.75), similar to that of \osdfm{} alone (Fig.~\ref{fig:reader}e).
The agreement of \osdfm{} with the leave-one-out consensus of the readers (0.58) was at the upper end of the range of the unaided readers (0.33 to 0.58) and between the values of the two original experts (0.50 and 0.71; Fig.~\ref{fig:reader}f).
With AI, reading time per image was 0.60 times as long for keratitis (95\% CI 0.55 to 0.65; median 12 seconds without and 8 seconds with AI) and 0.75 times as long for meibography (0.70 to 0.81; median 7 and 6 seconds; Fig.~\ref{fig:reader}g).
The mean self-reported confidence rose by 0.14 points for keratitis and 0.13 points for meibography on the 5-point scale.
Because the aided reading was always the second reading of the same cases, part of the time saving may reflect familiarity with the cases.

\subsection{Effects of initialisation, data diversity and components}\label{sec:res-ablation}

\begin{figure}[p]
\centering
\includegraphics[width=\textwidth]{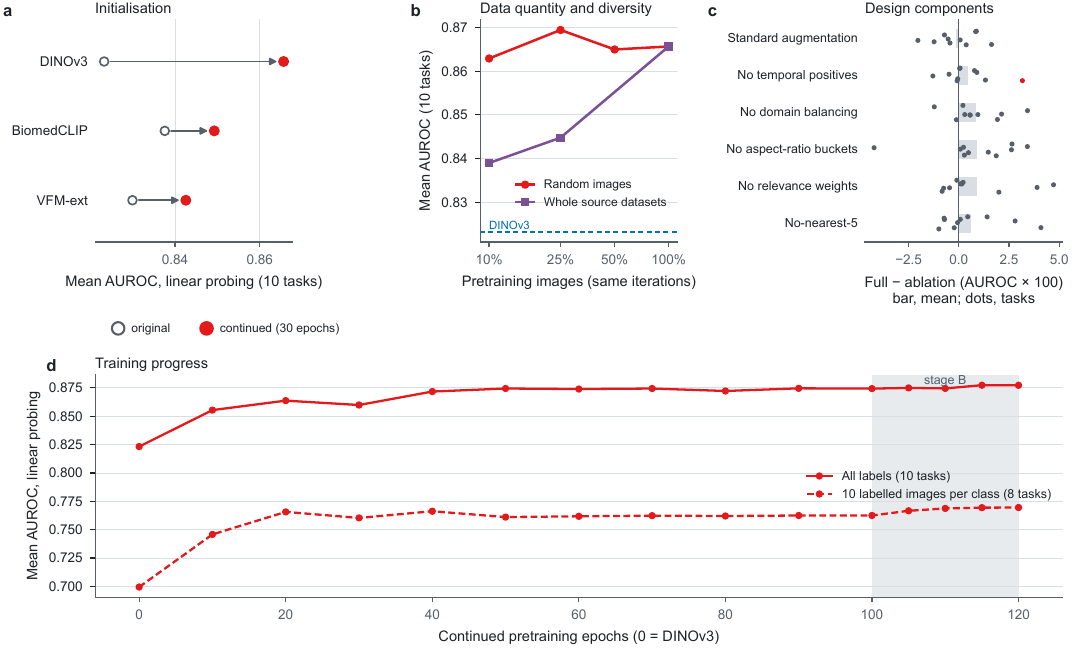}
\caption{\textbf{Effects of initialisation, data diversity and components.}
\textbf{a}, Continued pretraining from three initialisations (open circles, original model; filled circles, after 30 epochs of stage A).
\textbf{b}, Pretraining on random subsets of 10\%, 25\% and 50\% of the images or on subsets of 10\% and 25\% drawn by whole source units, with the number of iterations fixed; the dashed line shows DINOv3.
\textbf{c}, AUROC difference between the full stage A configuration and ablations that remove one design component, and a contamination control that excludes the 5\% of the pool most similar to the evaluation images (no-nearest-5; 30 epochs; all variants in Supplementary Table~8). Bars show the mean over the 10 classification tasks and dots individual tasks, with red dots marking differences significant after Holm correction within each ablation.
\textbf{d}, Linear-probing performance of snapshots during stage A and stage B, with all labels and with 10 labelled images per class.
All panels, mean AUROC of linear probing on the test sets; the validation curve of the weight interpolation is shown in Fig.~\ref{fig:pipeline}d and Supplementary Table~9.}
\label{fig:ablation}
\end{figure}

We ablated the pretraining choices with shorter runs (stage A only, 30 epochs) and compared each ablation with the same run using all components (Fig.~\ref{fig:ablation}; Methods).
The initialisation and the diversity of the pretraining sources had the largest effects.
Continued pretraining improved every starting point (mean linear-probing AUROC over 10 tasks from 0.838 to 0.849 for BiomedCLIP and from 0.830 to 0.843 for the VisionFM external-eye encoder).
DINOv3, however, gained the most, from 0.823 to 0.866, and ended highest although it started lowest of the three (Fig.~\ref{fig:ablation}a).
At a fixed number of training iterations, random subsets of 10\%, 25\% and 50\% of the images performed similarly to the full pool (0.863, 0.869 and 0.865 versus 0.866).
In contrast, a subset of the same size drawn by whole source units rather than by individual images, which covered 30 instead of 197 of the 214 source units, performed clearly worse (0.839 versus 0.863; Fig.~\ref{fig:ablation}b).
This subset also fell below DINOv3 in frozen segmentation (mean Dice 0.796 versus 0.803; Supplementary Data~1). Together with the similar performance of the random subsets, this indicates that at this training budget the diversity of the pretraining data mattered more than its quantity, although sampling whole source units also changes the composition of imaging domains.
With longer training, quantity also mattered: the random 10\% subset trained for the full stage A schedule (\num{24100} iterations) reached 0.856 with all labels, compared with 0.874 for the full pool, although both reached 0.763 with 10 images per class (Supplementary Data~1).
The individual design components (ophthalmic augmentation, temporal positives from videos, domain-balanced sampling, aspect-ratio buckets and relevance weighting) each changed the mean linear-probing AUROC by at most 0.9 points.
None of the 176 paired comparisons favoured an ablation over the full configuration, and 13 favoured the full configuration after Holm correction (Fig.~\ref{fig:ablation}c and Supplementary Table~8).
Removing the 5\% of the pool most similar to the evaluation images (no-nearest-5; Methods) lowered the mean AUROC over the 10 classification tasks by 0.6 points (0.860 versus 0.866), with Holm-adjusted $P\geq0.05$ on every task.
This ablation was also not significantly worse than the full configuration on any of the 12 frozen-segmentation and 23 fine-tuning tasks, and the only significant difference favoured it (OSSN fine-tuning, Dice 0.733 versus 0.706; Supplementary Table~8), which argues against residual contamination.
Linear-probing performance plateaued after about 20 (10 images per class) to 50 (all labels) epochs of stage A (Fig.~\ref{fig:ablation}d).
Stage B changed the performance little with all labels (0.874 to 0.877) and added a small gain with 10 images per class (0.763 to 0.770).
For $\alpha$ between 0.5 and 0.9 (the weight of the stage B model), interpolating the stage B weights with those of DINOv3 gave a better mean validation rank than either the stage B model or DINOv3 alone in all three protocols, with a broad optimum between 60\% and 80\% stage B weight and the best mean rank over the three protocols at 70\% (Fig.~\ref{fig:pipeline}d and Supplementary Table~9).

\section{Discussion}\label{sec:discussion}
We developed \osdfm{}, a foundation model for ocular surface imaging obtained by continued self-supervised pretraining of a general-purpose vision model, and evaluated it against 11 models on a benchmark of 23 tasks.
\osdfm{} ranked first with frozen features and performed on par with the strongest baselines after full fine-tuning.
It was more label-efficient than the other models tested (all 11 in few-shot linear probing and three in label-efficient fine-tuning) and more robust to image degradation than all of them.
It ranked first on the external keratitis centre, whereas rankings under the other distribution shifts were mixed and the differences small.
In a reader study, AI assistance improved the keratitis diagnoses of five of six ophthalmologists and their agreement with the reference meibomian gland grade, but it also lowered their sensitivity for fungal keratitis, which the model recognised poorly.

Our results refine the question of when domain-specific pretraining is worthwhile.
General-purpose models trained on billions of natural images are now strong enough that, with abundant labels and full fine-tuning, a domain-specific model adds little accuracy.
A similar trend has been reported for retinal imaging.
There, fine-tuned general-purpose DINOv2 models matched or exceeded the retina-specific RETFound for ocular disease detection, although not for systemic disease prediction \cite{hou2026dinov2retina}, and recent generalist models have narrowed, although not closed, the gap to specialist models \cite{zhou2025generalist}.
Natural-image pretraining has also transferred well to other medical image classification tasks \cite{huix2024natural}.
The advantage of domain pretraining appears instead in the settings that are common in clinical applications: when only a few hundred labelled images are available, when features are reused without fine-tuning, for example with lightweight heads on limited hardware, and when images are of lower quality than those of curated research datasets.
Earlier ophthalmic foundation models were pretrained with masked image modelling on large retinal collections \cite{zhou2023retfound}, on multimodal ophthalmic collections dominated by retinal images \cite{qiu2024visionfm} or on large private ocular surface collections from multiple devices \cite{ospm2025}.
In contrast, \osdfm{} builds on a stronger self-distillation initialisation and needs far less data and compute, about 63 GPU-hours on a single GPU for pretraining, excluding the pretraining of DINOv3 itself.
With 86 million parameters, it is also less than a third of the size of the ViT-L ophthalmic models RETFound and OSPM (303 million), which matters for deployment on limited hardware.
Published task-specific models were mostly evaluated on random image-level splits with their own training settings, so their scores are not directly comparable with ours (Supplementary Table~10).
Conversely, we used one recipe for all models, and per-model tuning might change individual results, including those of \osdfm{}.
Our ablations suggest a practical recipe for other specialties with limited data.
This recipe is to start from the strongest available general-purpose model, to sample as many sources as possible when the collection must be limited, and to retain part of the generic knowledge by interpolating the domain-adapted weights with the initialisation.

The improvements in label efficiency and robustness may be clinically relevant.
Many ocular surface conditions are rare, for example fungal keratitis outside tropical regions or OSSN, so models for them will continue to be trained on small datasets.
Screening applications based on smartphones or portable slit lamps will also have to cope with blur, poor illumination and compression.
In the reader study, aided readers were on average slightly more accurate than the model alone (57.2\% versus 54.5\%), and the only reader who did not benefit, a cornea specialist, was already more accurate than the model without assistance.
Readers changed 120 wrong answers to correct ones when the AI was correct, but 65 of the 96 affected correct answers to wrong ones when it was wrong.
This automation bias was most visible for fungal keratitis, which every model recognised poorly and which the readers diagnosed less often with AI than without (sensitivity 31\% versus 50\%).
An assistant with a known class-specific weakness can therefore lower the performance of clinicians on exactly the cases where it fails.
Before clinical use, such a tool would need more fungal training cases, explicit communication of its class-specific limitations and training of users against over-reliance.
For meibography, the model agreed with the reader consensus as well as the most consistent unaided readers and within the range of the two original experts, consistent with grading being limited by inter-observer variability rather than by the model.
The shorter reading times with AI must be interpreted with caution because the aided reading was always the second reading of the same cases.
These results support evaluating \osdfm{}-based tools as a second reader in prospective studies that also measure over-reliance.
In an independent meibography cohort, the gland atrophy derived from automated segmentation agreed with clinical grading at least as well as the atrophy derived from the reference masks.
This held for all models, not only \osdfm{}, so it supports automated quantification of meibomian gland dropout but does not distinguish between models.

This study has limitations.
First, most public datasets report no demographic information, so performance across sex, age and country could be examined for only a few tasks.
Several benchmark datasets also lack patient identifiers, so their splits were based on near-duplicate grouping or on the official splits, and their scores may be optimistic.
We mark these tasks in Supplementary Tables~1 and~2. When ranks were recomputed without them and without the two supplementary Roboflow tasks, \osdfm{} still ranked first in linear probing (mean rank 2.2) and, narrowly, in fine-tuning (3.0 versus 3.3 for DINOv2), whereas DINOv2 ranked first in frozen segmentation (1.6 versus 1.9 for \osdfm{}, within the critical difference).
Second, all models, including \osdfm{}, recognised fungal keratitis poorly in the external keratitis cohort. After fine-tuning, \osdfm{} (probabilities averaged over the five fold models) identified 21 of the 66 fungal keratitis images and 6 of the 24 fungal cases of the reader study, and DINOv2 and DINOv3 identified 4 and 15 of the 66 images.
Fungal keratitis was mostly mistaken for herpes simplex or bacterial keratitis (Supplementary Fig.~8).
In addition, \osdfm{} was weaker than other models for anaemia detection in patients aged 60 years or older, although the confidence intervals overlapped.
Both findings limit its direct use in these settings.
Third, the reader study involved six readers, all co-authors, interpreting retrospective public images in a fixed order of unaided and aided sessions. With so few readers, the reader-level sign-flip test was not significant ($P = 0.063$), and the study cannot replace prospective validation in clinical workflows.
Finally, a large share of the pretraining images came from the web and the literature, whose provenance and labels are uncertain, so we release only the images whose licences permit redistribution, together with the model weights and the full source lists.
Future work could pair \osdfm{} with text supervision, as recent vision-language models do mainly for retinal images \cite{li2025visionunite,shi2025eyeclip}, to support report generation and open-vocabulary diagnosis of ocular surface disease.

In summary, continued self-supervised pretraining of a general-purpose vision model on a diverse collection of ocular surface images can yield a foundation model, \osdfm{}, that enables label-efficient and robust image analysis.
We make it available to support the development of ocular surface AI with limited labelled data.

\section{Methods}\label{sec:methods}
\subsection{Pretraining data}\label{sec:m-data}

\textbf{Sources.}
We collected ocular surface images from four types of sources.
These were (i) public datasets released on figshare, Zenodo, Dataverse, Mendeley Data, Dryad and Kaggle, (ii) community image collections (Roboflow Universe) and web images, (iii) figures of open-access ophthalmology articles and the images of IRIS-120K, which were collected from books, websites and public datasets \cite{iris120k}, and (iv) \num{7273} frames of meibography videos recorded at our institution under the ethics approval of this study (see Ethics).
Only photographic images of the ocular surface and anterior segment were kept.
Fundus photographs, optical coherence tomography, in vivo confocal microscopy, corneal topography and specular microscopy were excluded.

\textbf{Curation.}
Exact duplicates were removed by MD5 hash.
Near-duplicates (crops, colour changes, augmented copies and adjacent video frames) were detected with the cosine similarity of $16\times16$ thumbnails under eight flips and rotations, confirmed with perceptual-hash distances and clustered.
One representative per cluster was kept, with preference for unaugmented originals of higher resolution.
We also removed heavily augmented training sets (mosaic, cut-out or added noise), synthetic eyes, images with a short side below 64 pixels, blank images, non-photographic images such as drawings and charts, and images that CLIP \cite{radford2021clip} classified as faces, after visual confirmation.
Every source was reviewed on thumbnail grids and assigned an imaging domain and a relevance level (core, related or optional).
For example, near-infrared iris recognition images and surgical microscope frames were rated optional.
The final pool contained \num{123703} images, representing \num{357318} source images from 214 source units.
By imaging domain, it consisted of external eye photographs (47\%), slit-lamp photographs (29\%), meibography (9\%), surgical microscope frames (6\%), near-infrared images (5\%), visible-light close-ups (2\%) and fluorescein-stained images (1\%).

\textbf{Separation from the evaluation data.}
All images of every dataset used for evaluation, including images not used by any task (\num{26379} images in total), were excluded from the pool together with every near-duplicate cluster that contained them.
The meibography videos recorded at our institution came from patients other than those of the two in-house evaluation datasets.
We then checked the pool against the evaluation images in four ways.
First, we matched exact and near-duplicates across sources, including re-uploads of public datasets on Kaggle and Roboflow.
Second, we detected crops and copies with SIFT keypoints, RANSAC homography and normalised cross-correlation.
Third, we excluded all figures from articles that published an evaluation dataset or shared at least two authors with it within the same disease and imaging scope (9 articles, 87 images).
Fourth, in a feature-space audit, we retrieved the five nearest pool images of every evaluation image under DINOv2 ViT-S/14 \cite{oquab2024dinov2} features and tested all \num{92253} pairs with the same keypoint and cross-correlation check, which found four further copies that were confirmed visually and removed (Supplementary Table~11).
Feature similarity alone could not separate copies from different eyes imaged with the same device.
On 500 synthetic copies of evaluation images (crops keeping 55--90\% of the area, rescaling, colour changes and JPEG compression), the audit detected 84.8\%, from which we estimate that about 0.7 copies remained undetected in the pool.
As a final control, we pretrained an ablation without the 5\% of the pool (\num{6185} images) most similar to any evaluation image among the pairs retrieved in the audit (cosine similarity of at least 0.868; no-nearest-5, see Ablations).

\subsection{Model and pretraining}\label{sec:m-pretrain}

\textbf{Architecture and objective.}
\osdfm{} is a ViT-B/16 \cite{dosovitskiy2021vit} with rotary position embeddings and four register tokens, initialised from DINOv3 (\texttt{vit\_base\_patch16\_dinov3.lvd1689m}) \cite{simeoni2025dinov3}.
We continued self-supervised training with the DINOv2 objective \cite{oquab2024dinov2}, which combines three terms.
The first is a self-distillation loss on the class token (DINO \cite{caron2021dino}).
The second is a masked patch-token prediction loss (iBOT \cite{zhou2022ibot}), for which 10\% to 50\% of the patches were block-masked in half of the global crops.
The third is a KoLeo regulariser \cite{sablayrolles2019koleo} with a weight of 0.1.
The DINO and iBOT heads were separate three-layer projection heads (hidden size 2048, bottleneck 256, \num{16384} prototypes) and were initialised randomly.
Teacher outputs were centred with three Sinkhorn--Knopp iterations \cite{caron2020swav}, and the teacher was an exponential moving average of the student.

\textbf{Stage A.}
Ocular surface images vary widely in aspect ratio (meibography images, for example, are about 2:1).
We therefore drew each training step from one of three aspect-ratio buckets (1:1, 4:3 and 2:1) and one of three global-crop sizes per bucket (height $\times$ width in pixels: $192\times192$, $224\times224$ or $256\times256$; $160\times208$, $192\times256$ or $224\times288$; $128\times256$, $160\times320$ or $176\times352$; 128 to 256 tokens), with local crops of $96\times96$, $96\times128$ or $80\times160$ pixels.
Each image contributed two global crops (area scale 0.35 to 1.0) and eight local crops (area scale 0.05 to 0.35), with an aspect-ratio jitter of 0.8 to 1.25 outside the square bucket.
Images were sampled with replacement, with weights proportional to $n_d^{-0.5}$ multiplied by a relevance weight, where $n_d$ is the number of pool images in the image's imaging domain (the 670 images without a domain assignment formed their own group) and the relevance weight is 1.0, 0.6 or 0.3 for core, related or optional sources.
The total weight of each of the 546 meibography and surgical videos was capped at that of 32 frames.
With probability 0.5, the second global crop of a video frame was taken from a neighbouring frame of the same video (up to four frames apart), which provides natural positive pairs.
Instead of the photometric augmentations of DINOv2 (colour jitter, greyscale conversion, Gaussian blur and solarisation), we used an ophthalmic recipe.
Besides random resized crops and horizontal flips, it comprised milder colour jitter, greyscale conversion with a probability of 0.05, white-balance and gamma changes, illumination gradients and vignetting, specular highlights, Gaussian, defocus and motion blur, Gaussian sensor noise and JPEG compression (probability 0.2, quality 30 to 90).
Hue was not perturbed and greyscale conversion was not applied for fluorescein-stained images.
For greyscale (near-infrared and meibography) images, hue, saturation, white balance and greyscale conversion were not applied.
Stage A ran for 100 epochs (\num{24100} iterations, one epoch being the pool size divided by the global batch) with a global batch of 512 images.
We used AdamW ($\beta_1=0.9$, $\beta_2=0.999$) with a learning rate of $5\times10^{-4}\times\sqrt{512/1024}$, 5 warm-up epochs and cosine decay to $10^{-6}$, a weight decay increasing from 0.04 to 0.2, a layer-wise learning-rate decay of 0.9 to preserve the early blocks of the initialisation, drop path 0.1 and gradient clipping at 3.0.
Because the heads started from random weights, the backbone and the last (prototype) layer of each head were frozen during the first epoch.
The teacher momentum increased from 0.994 to 1.0 and the teacher temperature from 0.04 to 0.07 over 10 epochs, with a student temperature of 0.1.

\textbf{Stage B.}
Starting from the stage A student, teacher and heads, we trained for 20 further epochs at high resolution on the pool images with a short side of at least 384 pixels (\num{71255} images).
Global crops contained 576 to \num{1024} tokens (1:1, $384\times384$, $448\times448$ or $512\times512$; 4:3, $336\times448$, $384\times512$ or $432\times576$; 2:1, $288\times576$, $320\times640$ or $352\times704$ pixels), and six local crops of $128\times128$, $128\times176$ or $112\times224$ pixels were used.
The global batch was 128, the learning rate $2\times10^{-4}\times\sqrt{128/1024}$ with 1 warm-up epoch, the weight decay 0.2, the teacher momentum increasing from 0.998 to 1.0 with a cosine schedule and the teacher temperature 0.07.
Following DINOv3 \cite{simeoni2025dinov3}, we added a Gram anchoring loss (weight 1.0) that keeps the patch-to-patch similarity structure of the student close to that of a frozen copy of the stage A teacher.
The stage B teacher after epoch 20 was used, and this checkpoint was fixed before any evaluation.
We refer to the stage A teacher after epoch 100 as OSDFM-A and to this stage B teacher as OSDFM-B.

\textbf{Weight interpolation.}
The final \osdfm{} weights are a per-tensor interpolation $\theta = \alpha\,\theta_{\text{B}} + (1-\alpha)\,\theta_{\text{DINOv3}}$ of the stage B teacher and the DINOv3 initialisation \cite{wortsman2022wiseft,wortsman2022soups}.
We evaluated $\alpha=0.25$, 0.5, 0.6, 0.7, 0.75, 0.8 and 0.9 on the validation splits of all tasks (0.75, evaluated in an earlier round, is not shown in Fig.~\ref{fig:pipeline}d and Supplementary Table~9) and selected $\alpha=0.7$, which had the best mean rank averaged over the three protocols (with fine-tuning as the predefined tie-breaker).
Test sets were not used for this choice (see Model development).

\textbf{Implementation.}
All pretraining settings are listed in Supplementary Table~12.
Pretraining used PyTorch 2.6.0 and timm 1.0.30 with bfloat16 mixed precision and gradient checkpointing on one NVIDIA L40S GPU (48 GB), with gradient accumulation to reach the global batch.
Stage A took about 46 hours (6.9 s per iteration, 10.5 GB of memory) and stage B about 17 hours (\num{11120} iterations, 5.4 s per iteration).

\textbf{MAE-OSD.}
To separate the effect of the pretraining data from that of the objective, we continued the pretraining of the ImageNet MAE ViT-B/16 \cite{he2022mae} on the same pool with the same sampling weights.
We used a mask ratio of 0.75, normalised pixel targets and a randomly initialised eight-layer decoder of width 512.
Inputs were drawn from three aspect-ratio buckets at about 224 pixels, with random resized crops (area scale 0.2 to 1.0) and horizontal flips as the only augmentations.
Training ran for 100 epochs (\num{12000} iterations, about 3.6 hours on one L40S GPU) with a global batch of \num{1024}.
We used AdamW ($\beta_1=0.9$, $\beta_2=0.95$, weight decay 0.05) with a learning rate of $1.5\times10^{-4}\times$ batch/256, 5 warm-up epochs, cosine decay to $10^{-6}$ and gradient clipping at 3.0.

\subsection{Downstream benchmark}\label{sec:m-bench}

The benchmark (Supplementary Tables~1 and~2) contains 23 tasks from 16 evaluation datasets, of which 14 are public and 2 are in-house.
The public datasets are SLID \cite{xu2025slid}, SLID-E \cite{slide2024}, SLP-VLD \cite{qian2026slpvld}, the multimodal slit-lamp infectious keratitis dataset \cite{li2025keratitis,li2026kerafusionnet}, SUSTech-SYSU \cite{deng2020sustech}, SLIT-Net \cite{loo2021slitnet}, SDCTrans \cite{yang2025sdctrans}, a multi-centre tear meniscus dataset \cite{chen2025tearmeniscus}, Eyes-defy-anemia \cite{dimauro2023anemia}, MCOA \cite{ma2025mcoa}, MGD-1K \cite{saha2022mgd1k} with the external CAMG cohort \cite{li2025camg,li2025camgdata}, CatScreen \cite{khurshid2026catscreen}, and pterygium and ocular surface squamous neoplasia (OSSN) segmentation sets from Roboflow Universe \cite{roboflowpterygium,roboflowossn}.
The provenance of the two Roboflow sets could not be fully traced, and the OSSN file names contained patient names, which were replaced by hashes before any use.
In addition, we used two in-house clinical datasets from the Lo Fong Shiu Po Eye Centre, Hong Kong, namely a three-class conjunctival redness dataset and a meibography cohort with clinical grading.
We used official splits where available (SLID-E, SLP-VLD with the Bijie centre as test set, MGD-1K and the seven folds of SLIT-Net).
Otherwise we used five-fold cross-validation grouped by patient or, when no patient identifier existed, by near-duplicate group of at most 12 images (SLID, SUSTech-SYSU, tear meniscus and pterygium). In cross-validation, each fold served once as the test set, the following fold as the validation set and the remaining folds as the training set (for SLIT-Net, the preceding official fold was used for validation); in leave-one-centre-out splits, one fold of the remaining centres was used for validation. For infectious keratitis, patient identifiers that shared byte-identical or near-duplicate images were merged into one unit (internal centre, 422 images from 207 patients in 202 units; external centre, 943 images from 316 patients in 289 units), and the folds and bootstrap clusters were based on these units.
Tasks without patient-level splits are marked in Supplementary Tables~1 and~2.
The external test sets were the Zhejiang Eye Hospital centre for infectious keratitis (943 images from 316 patients, with the internal Aier Guangming centre split into five patient-level folds) and the CAMG paediatric meibography cohort.
As additional analyses, we used an Italy-to-India split for anaemia and leave-one-centre-out splits over five centres for tear meniscus segmentation.
For CatScreen, whose official test set has only 40 images, we used patient-level five-fold cross-validation of the 200 clean images and report the official split in Supplementary Data~1.
The primary metrics were the area under the receiver operating characteristic curve (AUROC, macro-averaged over classes for multi-class and multi-label tasks), the mean absolute error for haemoglobin regression and, for segmentation, the Dice coefficient computed per image, averaged for each class over the images with a non-empty reference mask of that class and then averaged over classes.
Labels and masks were used as released, without re-annotation.
One in-house meibography image whose gland mask was empty was removed, and no values were imputed.
In an early version of the in-house meibography sets, some palette-encoded source masks had been read with inverted polarity. This was corrected before all reported analyses.

\subsection{Comparison models}\label{sec:m-baselines}

We compared \osdfm{} with 11 models (Supplementary Table~13).
These were a ViT-B/16 supervised on ImageNet-21k and fine-tuned on ImageNet-1k (Sup-IN21k; AugReg ImageNet-21k weights fine-tuned on ImageNet-1k, timm tag augreg2 \cite{steiner2022augreg}), the masked autoencoder (MAE) ViT-B/16 pretrained on ImageNet-1k (MAE-IN1k) \cite{he2022mae}, CLIP ViT-B/16 (OpenAI) \cite{radford2021clip}, DINOv2 ViT-B/14 with four registers \cite{oquab2024dinov2,darcet2024registers}, DINOv3 ViT-B/16 \cite{simeoni2025dinov3}, the image encoder of BiomedCLIP \cite{zhang2023biomedclip}, the slit-lamp and external-eye encoders of VisionFM (VFM-slit and VFM-ext) \cite{qiu2024visionfm}, RETFound pretrained on colour fundus photographs (ViT-L/16) \cite{zhou2023retfound}, OSPM (ViT-L/16) \cite{ospm2025} and MAE-OSD.
Public weights were used with the input normalisation of their original pretraining (the CLIP mean and standard deviation for CLIP and BiomedCLIP, a mean and standard deviation of 0.5 per channel for Sup-IN21k and the ImageNet mean and standard deviation for all other models).

\subsection{Evaluation protocols}\label{sec:m-eval}

All images were resized with their aspect ratio preserved and padded (letterbox) to a task-specific size that was identical for all models (classification $384\times512$, segmentation $512\times672$, MGD-1K and CAMG meibography $384\times768$, tear meniscus $768\times1024$, portrait smartphone images of the anaemia dataset $512\times384$ for classification and regression and $672\times512$ for segmentation, and OSSN $512\times512$; height $\times$ width). For DINOv2 (patch size 14), inputs were padded to a multiple of 14 pixels and the outputs cropped back.

\textbf{Linear probing.}
The features were the concatenation of the class token and the mean patch token of the frozen backbone, standardised with the statistics of all training images of the split.
We fitted L2-regularised multinomial logistic regression (one-vs-rest for multi-label tasks) or ridge regression.
The regularisation strength was chosen on the validation set from a fixed grid: ten values of the inverse regularisation strength $C$ between $10^{-4}$ and 3, and six values of the ridge penalty between 0.1 and $10^4$.
For label efficiency, we repeated this procedure with 1, 5 and 10 labelled images per class and with 1\% and 10\% of the training labels (five random subsets each).
For single-label classification, label fractions were sampled per class with at least one image per class, so for the smaller tasks the 1\% subset coincided with the one-image-per-class subset.
For multi-label and regression tasks, the fraction was drawn at random from all training images, with at least two images.
The full validation set was kept for model selection, and the standardisation statistics were still computed from all training images, whose labels were not used.

\textbf{Training of segmentation and fine-tuned models.}
For segmentation, a light decoder took the features of blocks 4, 6, 8 and 12 (counted from 1, or blocks 6, 12, 18 and 24 for ViT-L models), projected each to 256 channels with a $1\times1$ convolution and concatenated them.
A convolution block and two convolution blocks with $2\times$ bilinear upsampling followed, and a $1\times1$ classifier at one quarter of the input resolution was bilinearly upsampled to the input size.
The segmentation loss was the sum of a cross-entropy term and a soft Dice loss. Tasks whose structures were stored as separate, possibly overlapping binary masks (SUSTech-SYSU, SLIT-Net, SDCTrans, the anaemia dataset, MGD-1K and CAMG, and the in-house meibography sets) used per-channel sigmoid binary cross-entropy and Dice over all channels; tasks with mutually exclusive class labels (tear meniscus, MCOA, SLID, pterygium and OSSN) used softmax cross-entropy and Dice over the foreground classes.
For classification, regression and multi-label tasks, the head was a layer normalisation, dropout of 0.1 and a linear layer applied to the concatenation of the class token and the mean patch token. Classification models were trained with cross-entropy and label smoothing of 0.1, multi-label models with binary cross-entropy and the haemoglobin regression model with a mean squared error on standardised targets.
During training, images were rescaled by a random factor between 0.8 and 1.2 relative to the letterbox scale, placed at a random position on the canvas, flipped horizontally with probability 0.5 and colour-jittered (brightness 0.2, contrast 0.2, saturation 0.1). Mixup and CutMix were not used.
All models were trained with one recipe adapted from RETFound \cite{zhou2023retfound} (optimiser, learning-rate schedule, layer-wise learning-rate decay and drop path), without per-model tuning, and the segmentation decoder and its learning rate were not tuned for any model.
This protocol compares the pretrained representations under identical conditions and does not necessarily yield the best achievable performance of each model.
We used AdamW with a weight decay of 0.05, 10 warm-up epochs followed by cosine decay to $10^{-6}$, gradient clipping at 3.0, bfloat16 mixed precision, a batch of 32 images for classification and 8 for segmentation, and 50 epochs for classification or 100 for segmentation.
The epoch with the best validation score was evaluated on the test and external sets.

\textbf{Frozen-backbone segmentation.}
The backbone was frozen and only the decoder was trained, with a base learning rate of $3\times10^{-2}\times$ batch/256.

\textbf{Full fine-tuning.}
All parameters were trained, with a base learning rate of $5\times10^{-3}\times$ batch/256, a layer-wise learning-rate decay of 0.65 and drop path 0.2.
For label-efficient fine-tuning, \osdfm{}, DINOv3, DINOv2 and MAE-OSD were fine-tuned with 10\% and 1\% of the training labels of the 10 classification tasks and haemoglobin regression (three random subsets each), with the same recipe and the full validation set.

\textbf{Robustness.}
Linear probes trained on clean images as above were evaluated on test images degraded after resizing.
We applied seven corruptions (Gaussian blur, Gaussian noise, JPEG compression, darkening, brightening, white-balance shift and down-sampling) at five severities.
For each of the 10 classification tasks (haemoglobin regression was excluded) we computed the retained discriminative performance $(\mathrm{AUROC}_{\text{degraded}}-0.5)/(\mathrm{AUROC}_{\text{clean}}-0.5)$ and averaged it over tasks and corruptions at the highest severity.

\textbf{Attention.}
We extracted the class-token attention of the last block, upsampled it to the image size and normalised it to sum to one over the image content.
Its overlap with the lesion masks of the segmentation tasks was measured by the enrichment, defined as the fraction of attention inside the mask divided by the fraction of the image covered by the mask (1 for attention unrelated to the lesion), and by the pixel-level AUROC, using a centred Gaussian prior as a reference.

\textbf{Aggregation.}
For cross-validated tasks, the test predictions of all folds were pooled before a metric was computed.
External sets were scored separately with each fold model, and the metrics were averaged.
Results over random seeds or subsets were averaged.

\subsection{Model development and use of the test sets}\label{sec:m-dev}

All design decisions after the main stage A and B runs (the weight interpolation ratio, distillation to the initialisation, learning-rate and layer-decay variants and the choice of a stage A checkpoint) were made with a development score computed only from the validation splits.
For each protocol, this score was the mean rank of the candidates across tasks, using the validation score at the selected regularisation strength (linear probing) or at the best epoch (fine-tuning and frozen segmentation).
Test and external results of the candidates were not inspected before the final model was fixed.

\subsection{Ablations}\label{sec:m-ablation}

Ablations used stage A only for 30 epochs, with 3 warm-up epochs and otherwise the settings of the main run except for the factor tested, and were evaluated by linear probing and frozen segmentation.
We tested standard DINOv2 instead of ophthalmic augmentations, no temporal positives, no domain balancing (no imaging-domain weight and no cap on video frames, with the relevance weights kept), no aspect-ratio buckets (square crops of a single size, $224\times224$ global and $96\times96$ local) and no relevance weighting.
For data quantity and diversity, we tested random image subsets of 10\%, 25\% and 50\% and subsets of 10\% and 25\% of the images drawn by whole source units, all with the number of iterations unchanged (the number of epochs multiplied by 10, 4 and 2), and a 10\% subset trained for the full stage A schedule.
We further tested initialisation from BiomedCLIP or the VisionFM external-eye encoder, Sinkhorn--Knopp centring per imaging domain, Gram anchoring to DINOv3 during stage A, and the no-nearest-5 control without the 5\% of the pool most similar to the evaluation images (see Separation from the evaluation data), which was also evaluated by full fine-tuning.
We also evaluated stage A snapshots every 10 epochs, stage B without Gram anchoring, distillation to the initialisation and learning-rate and layer-decay variants (Supplementary Data~1).

\subsection{Reader study}\label{sec:m-reader}

\textbf{Cases.}
For keratitis, we used one slit-lamp image per patient from the external Zhejiang Eye Hospital set, which was never used for training or model selection.
The 99 cases comprised all 24 patients with fungal keratitis and 25 randomly selected patients each with bacterial keratitis, herpes simplex keratitis and other corneal diseases.
In the source dataset, bacterial and fungal keratitis required compatible clinical findings and at least one positive smear or culture, whereas herpes simplex keratitis was diagnosed by three corneal specialists from the history, the clinical findings and the response to antiviral treatment \cite{li2025keratitis}.
For meibography, we used 100 of the 200 official MGD-1K test images, stratified by meiboscore.
The reference grade is the mean of three readings by each of two experts, rounded to the nearest grade with halves rounded up \cite{saha2022mgd1k}.

\textbf{Design.}
The readers were six ophthalmologists from four hospitals in mainland China (Shanghai, Qingdao and Ningbo), invited directly by M.Z. and not paid for their participation; none worked at the centre that provided the keratitis cases.
Recruitment closed on 25 November 2026 with six readers; no sample size was calculated in advance.
All readers (P.M., L.C., S.T., J.S., Z.L. and M.L.) are co-authors of this article; their contribution to this work was limited to the reader study. They were not involved in model development, case selection or the analysis, and they did not know the reference standard or the performance of the model before completing both phases.
The study used a fully crossed design in which every reader read all cases twice.
In phase 1, readers diagnosed the keratitis cases (bacterial, fungal or herpes simplex keratitis, or other corneal disease) and graded the meibography images (meiboscore 0 to 3 \cite{arita2008meiboscore}) without AI, each with a confidence rating from 1 to 5.
Phase 2 opened automatically at least 7 days after both phase 1 modules were completed.
It showed the same cases with new file names and in a new random order, together with the model's probability for each option.
The probabilities came from \osdfm{} fine-tuned with the recipe above on the keratitis task (mean over the five internal cross-validation fold models) and on MGD-1K (official training split).
Readers took part through a web application (Flask, in simplified Chinese, traditional Chinese or English) on their own computer, tablet or phone.
They registered with their name, institution and a PIN, reported their years of clinical experience, position and any cornea or ocular surface subspecialty, and gave informed consent online.
For each image we recorded the answer, the confidence, the time from image display to submission and the time during which the page was hidden.
Answers could not be changed after submission.

\textbf{Endpoints and analysis.}
The statistical analysis plan was registered on OSF (\url{https://osf.io/kdp83}) before any AI-assisted answer was analysed. Because it was registered after data collection had started, the registration also records which data had been viewed at that time and the one change to the plan, which concerned the reading-time measure.
The primary endpoint was keratitis diagnostic accuracy, defined as the proportion of cases whose four-class diagnosis matched the reference, with versus without AI assistance.
It was analysed with a logistic generalised linear mixed model of case-level correctness with AI assistance as a fixed effect and crossed random intercepts for reader and case, fitted by variational Bayes (statsmodels).
We report the difference in mean accuracy with a 95\% confidence interval from a two-way bootstrap that resamples readers and cases, and the two-sided $P$ value of the assistance effect.
The Obuchowski--Rockette method with readers and cases as random effects served as a sensitivity analysis.
Because fewer than ten readers were expected, the reader-level differences were also tested with an exact sign-flip permutation test.
Five secondary endpoints were reported without correction for multiplicity.
The first was the sensitivity for each keratitis class, in particular fungal keratitis.
The second was meiboscore agreement (quadratic weighted kappa) with the reference grade with and without AI, and with the leave-one-out consensus of the other readers, for which the two original MGD-1K experts and the unaided model were included as additional readers.
The remaining three were the change in confidence, the reading time per image and changes of answer between phases.
Reading time was taken as the interval between consecutive submissions recorded by the server minus the time the page was hidden, excluding the first image of each module and intervals longer than 10 minutes (breaks), and was log-transformed and analysed with a linear mixed model with the same random effects.
Changes of answer were counted as beneficial (wrong to correct) or harmful (correct to wrong), separately for cases on which the AI was correct or wrong, to quantify over-reliance on the AI.
The standalone performance of the model on the same cases is reported for reference.
Reader subgroups were defined by experience (recorded in bands of years; below versus at or above the median band) and by subspecialty (cornea or ocular surface specialists versus other ophthalmologists) and are reported descriptively.
Readers who did not complete both phases were excluded from paired analyses, and answers given after the AI module had been opened manually for testing were excluded.
Because unaided reading always preceded aided reading, the effect of AI assistance cannot be fully separated from a learning effect.
The wash-out of at least 7 days, the new file names and the new case order were intended to limit recall.

\subsection{Statistics and reproducibility}\label{sec:m-stats}

95\% confidence intervals were percentile intervals from 1,000 cluster bootstrap resamples, in which the resampled units were patients where available (the merged patient units for infectious keratitis) and otherwise eyes, near-duplicate groups or single images.
The same resamples were used for every model, so model differences were tested with a paired bootstrap.
The two-sided $P$ value was derived from the bootstrap standard error of the difference ($z=\Delta/\mathrm{s.e.}$), and $P$ values were corrected with the Holm method \cite{holm1979} within each family, defined as one protocol and one comparison model across tasks (for the label fractions, one fraction and one comparison model; for the ablations, one ablation versus the full configuration).
To summarise performance across tasks, models were ranked on each task by their test score in each protocol (1 = best; tied models received the average of their ranks), and these ranks were averaged over the tasks of the protocol; only tasks with results for all 12 models were included. Model rankings across tasks were compared with the Friedman test and the Nemenyi critical difference at $\alpha=0.05$ \cite{demsar2006}.
Calibration was measured with the expected calibration error over 15 equal-width bins of the top-label confidence.
Associations with clinical measurements were measured with Spearman's correlation and bootstrap confidence intervals.
All tests were two-sided with $\alpha=0.05$.
All main evaluations used one training run per split (fold), whereas the label-efficient settings used five (linear probing) or three (fine-tuning) random subsets.
All evaluations were run on the same type of GPU (NVIDIA L40S) with the same software versions, which were recorded with every result.
The benchmark statistics used Python 3.11.17 with NumPy 2.4.6, SciPy 1.17.1, scikit-learn 1.9.1 and pandas 3.1.0, and the reader study was analysed with Python 3.14.6, statsmodels 0.14.6 and scikit-learn 1.9.0.
No sample size was calculated in advance. The test sets were those defined by the source datasets, and the uncertainty of every estimate is reported with confidence intervals.
The study is reported following the Checklist for Artificial Intelligence in Medical Imaging (CLAIM 2024 \cite{tejani2024claim}; Supplementary Table~14).

\subsection{Ethics}\label{sec:m-ethics}

This study received ethical approval from the Human Research Ethics Committee of the University of Hong Kong (reference no.\ EA260395).
The in-house meibography cohort with clinical grading and the three-class conjunctival redness dataset were collected retrospectively from consecutive patients at the Lo Fong Shiu Po Eye Centre, Hong Kong, and their use was covered by the same approval.
All images and clinical data were anonymised before analysis, and the committee waived the requirement for informed consent for this retrospective use.
The meibography videos recorded at our institution and used for pretraining were covered by approval EA260395.
The reader study was covered by the same approval, and readers gave informed consent online before starting, with the time of consent recorded.
Public datasets were used under their licences, and identifying information in file names was replaced by hashes before any use.

\subsection{Use of AI tools}\label{sec:m-ai}

Claude Code (Anthropic), a large-language-model coding assistant, was used to help write analysis and evaluation code and to edit the language of the manuscript.
The authors reviewed and verified all code and text and take full responsibility for the content of this article.

\subsection{Reporting summary}\label{sec:m-reporting}

Further information on research design is available in the Nature Portfolio Reporting Summary linked to this article.

\backmatter
\bmhead{Data availability}
The pretraining images whose licences permit redistribution are available at Zenodo (\url{https://doi.org/10.5281/zenodo.24588588})~\cite{zhu2026osdpretrain}, together with the list of all pretraining sources (URLs, DOIs or PubMed Central identifiers) and the file hashes of all pretraining images.
Pretraining images from sources that do not permit redistribution are not shared but can be obtained from these sources.
The 14 public evaluation datasets used for fine-tuning and testing are available from their original sources, which are cited in Supplementary Tables~1 and~2. The download links, processed splits, label files and pre-processing code that rebuild the benchmark from the original downloads are available at \url{https://github.com/meiluzhu/OSDFM}.
The in-house data (three-class conjunctival photographs, the meibography cohort with clinical grading and the institutional meibography videos) are not publicly available because they contain patient data and the ethics approvals do not permit public release.
These data can be requested from the corresponding author in de-identified form for non-commercial academic research. Requests will be answered within four weeks, and access requires approval by the Human Research Ethics Committee of the University of Hong Kong and the Lo Fong Shiu Po Eye Centre and a data use agreement. Per-reader and aggregate results of the reader study are provided in Supplementary Data~1. Individual reader responses are available from the corresponding author on reasonable request, subject to the consent of the readers.
All results underlying the figures and tables, with 95\% confidence intervals and paired tests, are provided in Supplementary Data~1.

\bmhead{Code availability}
The code for pretraining, evaluation, statistics and rebuilding the benchmark is available at \url{https://github.com/meiluzhu/OSDFM} under the MIT licence and archived at Zenodo (\url{https://doi.org/10.5281/zenodo.25225534})~\cite{zhu2026osdfmcode}. The weights of all models trained in this study, including \osdfm{}, OSDFM-A, OSDFM-B, MAE-OSD and the ablation models, are available at \url{https://huggingface.co/lobsterzml/OSDFM}.
\bmhead{Supplementary information}
Supplementary Information (Supplementary Figs.~1--8 and Supplementary Tables~1--14, including a comparison with published task-specific models, the reader-study cases and the CLAIM checklist) and Supplementary Data~1 (results of all models, protocols, tasks and settings with 95\% confidence intervals and paired tests, and per-reader and aggregate reader-study results) accompany this paper.

\bmhead{Acknowledgements}
This study was funded by the Innovation and Technology Fund of Hong Kong, China (ITS/341/23). The funder played no role in study design, data collection, analysis and interpretation of data, or the writing of this manuscript. We thank Ni Chen, Yanmin Zhu, Shuo Zhu, Haitao Nie, Rongzhou Chen, Yuqing Cao, Chutian Wang, Haosen Liu, Jingyan Chen, Yuzhe Zhang and Chao Qu of the Imaging Systems Laboratory, The University of Hong Kong, for their help with data collection. We also thank the providers of the public datasets and the HPC facilities of The University of Hong Kong for computing resources.

\bmhead{Author contributions}
M.Z. conceived and designed the study, curated the data, developed the methodology and software, performed the experiments and analyses, prepared the figures and wrote the original draft. Z.W. curated the data and performed experiments. A.M. collected and curated the data. P.M., L.C., S.T., J.S., Z.L. and M.L. took part in the reader study as readers and contributed to the interpretation of its results. A.L. provided the clinical data and resources and contributed to the clinical validation and interpretation. E.Y.L. supervised and administered the project. Y.L., A.L., V.T. and E.Y.L. acquired funding. All authors reviewed and edited the manuscript, and read and approved the final manuscript.

\bmhead{Competing interests}
The authors declare no competing interests.

\bibliography{references}

\clearpage

\clearpage %
\begin{sidewaystable}
\caption{\textbf{Summary of performance by evaluation protocol.} Rank, mean rank of each model across tasks (1 = best); Wins, number of tasks on which the model ranked first; B/N/W, number of tasks on which \osdfm{} was significantly better / not significantly different / significantly worse than the model (paired cluster bootstrap, two-sided, Holm correction within each protocol and comparator, $\alpha=0.05$); AUROC and Dice, mean test AUROC over the 10 classification tasks and mean test Dice over the 12 segmentation tasks (the haemoglobin regression task is included in the ranks but not in the means). Bold, best value in each column. Rows are ordered by the mean rank in linear probing. Linear probing, 11 classification and regression tasks; frozen segmentation, 12 segmentation tasks; full fine-tuning, 23 tasks. MAE-OSD, masked autoencoder continued on the pretraining pool of \osdfm{}; VFM-slit and VFM-ext, slit-lamp and external-eye encoders of VisionFM; MAE-IN1k, masked autoencoder pretrained on ImageNet-1k; Sup-IN21k, supervised ImageNet-21k model.}
\label{tab:overview}
\centering\footnotesize
\setlength{\tabcolsep}{4pt}
\begin{tabular}{lccccccccccccc}
\toprule
 & \multicolumn{4}{c}{Linear probing} & \multicolumn{4}{c}{Frozen segmentation} & \multicolumn{5}{c}{Full fine-tuning}\\
\cmidrule(lr){2-5}\cmidrule(lr){6-9}\cmidrule(lr){10-14}
Model & Rank & Wins & B/N/W & AUROC & Rank & Wins & B/N/W & Dice & Rank & Wins & B/N/W & AUROC & Dice\\
\midrule
OSDFM & \textbf{2.0} & 9 & -- & \textbf{0.885} & \textbf{1.8} & 7 & -- & \textbf{0.815} & \textbf{2.9} & 8 & -- & \textbf{0.912} & \textbf{0.828}\\
OSPM & 3.9 & 1 & 4/7/0 & 0.834 & 6.8 & 0 & 9/3/0 & 0.785 & 7.4 & 1 & 15/8/0 & 0.870 & 0.794\\
MAE-OSD & 5.3 & 0 & 6/5/0 & 0.833 & 3.6 & 1 & 7/4/1 & 0.796 & 4.6 & 0 & 4/18/1 & 0.899 & 0.816\\
BiomedCLIP & 5.7 & 0 & 8/2/1 & 0.838 & 11.3 & 0 & 12/0/0 & 0.776 & 9.8 & 0 & 15/8/0 & 0.875 & 0.790\\
VFM-slit & 6.0 & 0 & 6/5/0 & 0.835 & 7.5 & 0 & 10/2/0 & 0.785 & 8.9 & 0 & 16/7/0 & 0.867 & 0.798\\
VFM-ext & 6.5 & 0 & 7/4/0 & 0.830 & 7.5 & 0 & 11/1/0 & 0.786 & 8.1 & 0 & 14/9/0 & 0.874 & 0.801\\
DINOv2 & 7.5 & 0 & 9/2/0 & 0.820 & 2.4 & 4 & 4/7/1 & 0.807 & \textbf{2.9} & 10 & 4/17/2 & 0.896 & \textbf{0.828}\\
DINOv3 & 7.5 & 0 & 11/0/0 & 0.823 & 4.2 & 0 & 6/6/0 & 0.803 & 3.0 & 3 & 2/19/2 & 0.908 & 0.823\\
MAE-IN1k & 7.7 & 0 & 8/3/0 & 0.810 & 7.9 & 0 & 9/3/0 & 0.784 & 6.4 & 0 & 8/14/1 & 0.878 & 0.806\\
RETFound & 8.1 & 1 & 7/4/0 & 0.801 & 8.9 & 0 & 10/2/0 & 0.774 & 9.8 & 0 & 15/8/0 & 0.856 & 0.788\\
CLIP & 8.8 & 0 & 9/2/0 & 0.808 & 6.9 & 0 & 10/2/0 & 0.788 & 7.0 & 1 & 13/10/0 & 0.863 & 0.804\\
Sup-IN21k & 9.1 & 0 & 8/3/0 & 0.808 & 9.2 & 0 & 12/0/0 & 0.784 & 7.1 & 0 & 13/10/0 & 0.877 & 0.804\\
\bottomrule
\end{tabular}
\end{sidewaystable}

\clearpage


\section*{Supplementary material}

# Supplementary Information

A foundation model for label-efficient analysis of ocular surface images


Meilu Zhu, Zhiwei Wang, Yuxing Li, Axiu Mao, Pei Mou, Liang Chen, Shiyi Tang, Jian Song, Zhiyong Liu, Min Liu, Vincent Tam, Allie Lee, Edmund Y. Lam


**Contents**

Supplementary Figs. 1–8; Supplementary Tables 1–14 (Supplementary Tables 1 and 2, benchmark tasks; Supplementary Table 10, comparison with published task-specific models; Supplementary Table 7, reader-study cases; Supplementary Table 11, overlap audit between the pretraining and evaluation data; Supplementary Table 14, CLAIM 2024 checklist). Supplementary Data 1 (separate Excel file): every result of all models, protocols, tasks and settings with 95% confidence intervals, all paired tests, robustness, calibration, subgroup and interpolation results, and per-reader and aggregate reader-study results.

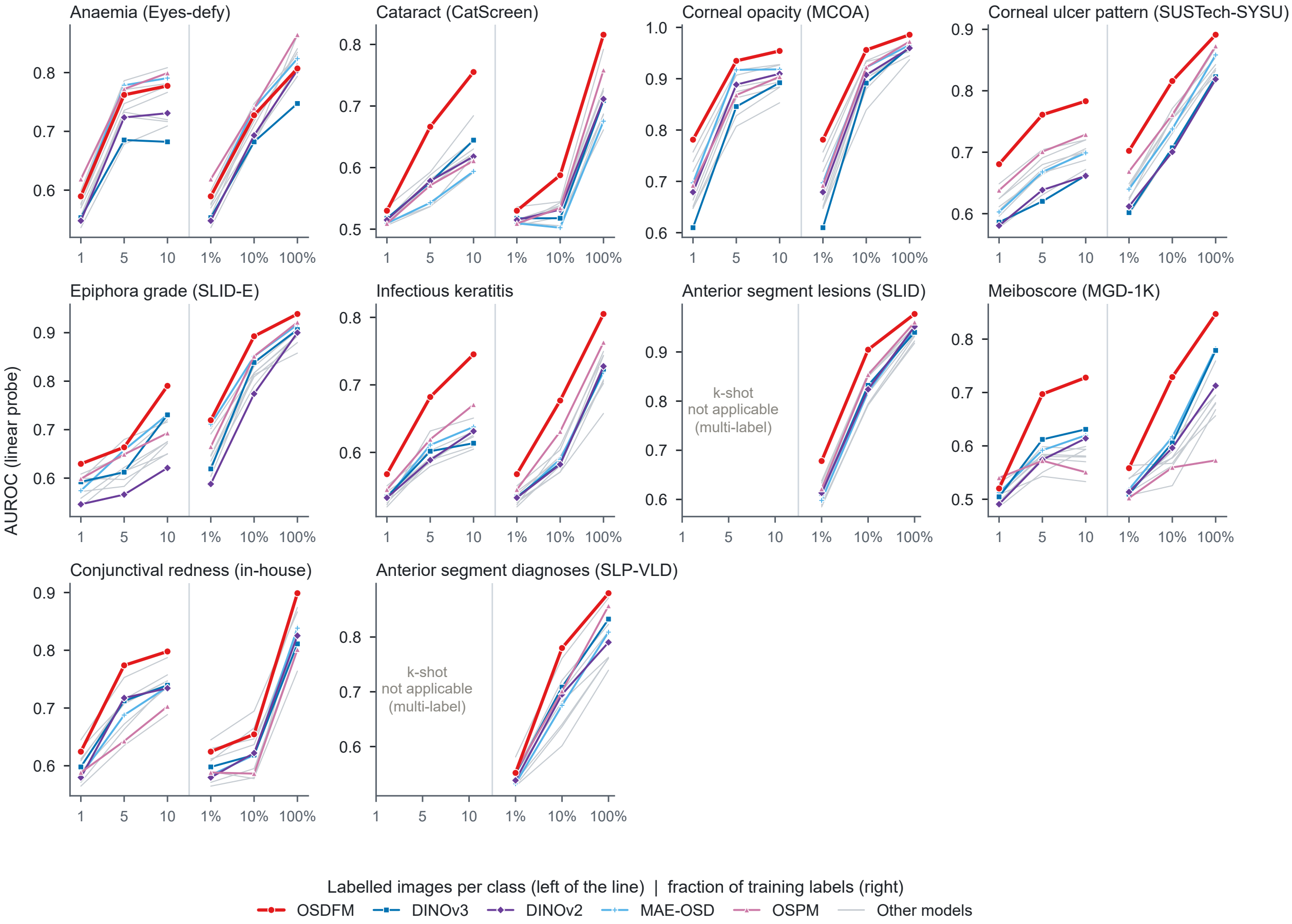


**Supplementary Fig. 1: Label efficiency of linear probing, per task.** Test AUROC with 1, 5 and 10 labelled images per class (first part of each panel; single-label tasks only, so not shown for the multi-label SLID lesion and SLP-VLD tasks) and with 1%, 10% and 100% of the training labels (second part), mean of five random label subsets. Highlighted models in colour; all other comparison models in grey.

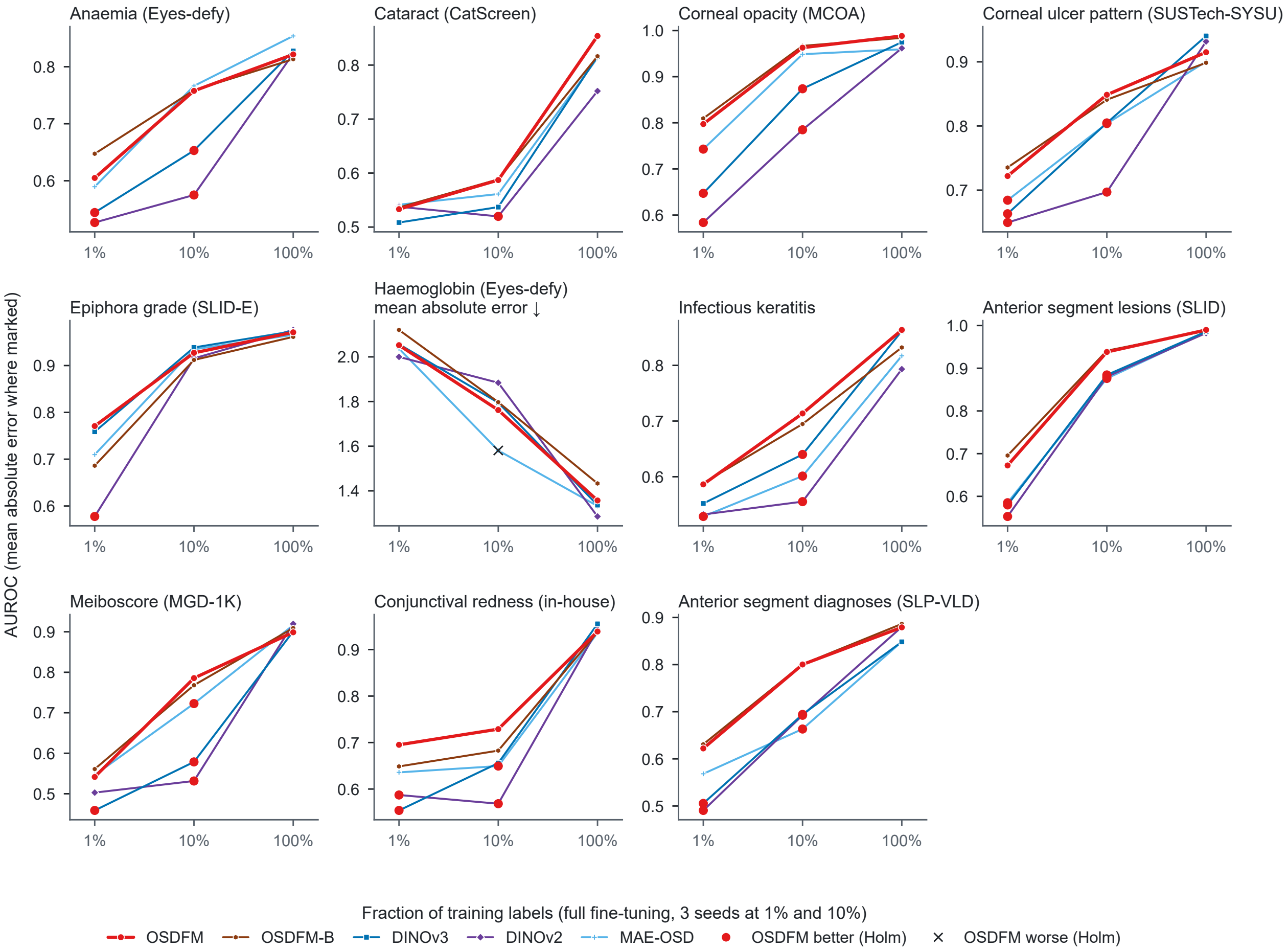


**Supplementary Fig. 2: Full fine-tuning with 1% and 10% of the training labels, per task.** Test AUROC (mean absolute error for haemoglobin regression, lower is better), mean of three random label subsets at 1% and 10%; 100%, full fine-tuning with all labels. OSDFM-B, the stage B weights before interpolation with DINOv3, is shown for reference. Filled red circles, OSDFM significantly better than the marked model; dark crosses, significantly worse (paired cluster bootstrap, Holm correction within each label fraction and comparator). Significance was tested only against DINOv3, DINOv2 and MAE-OSD, not against OSDFM-B.

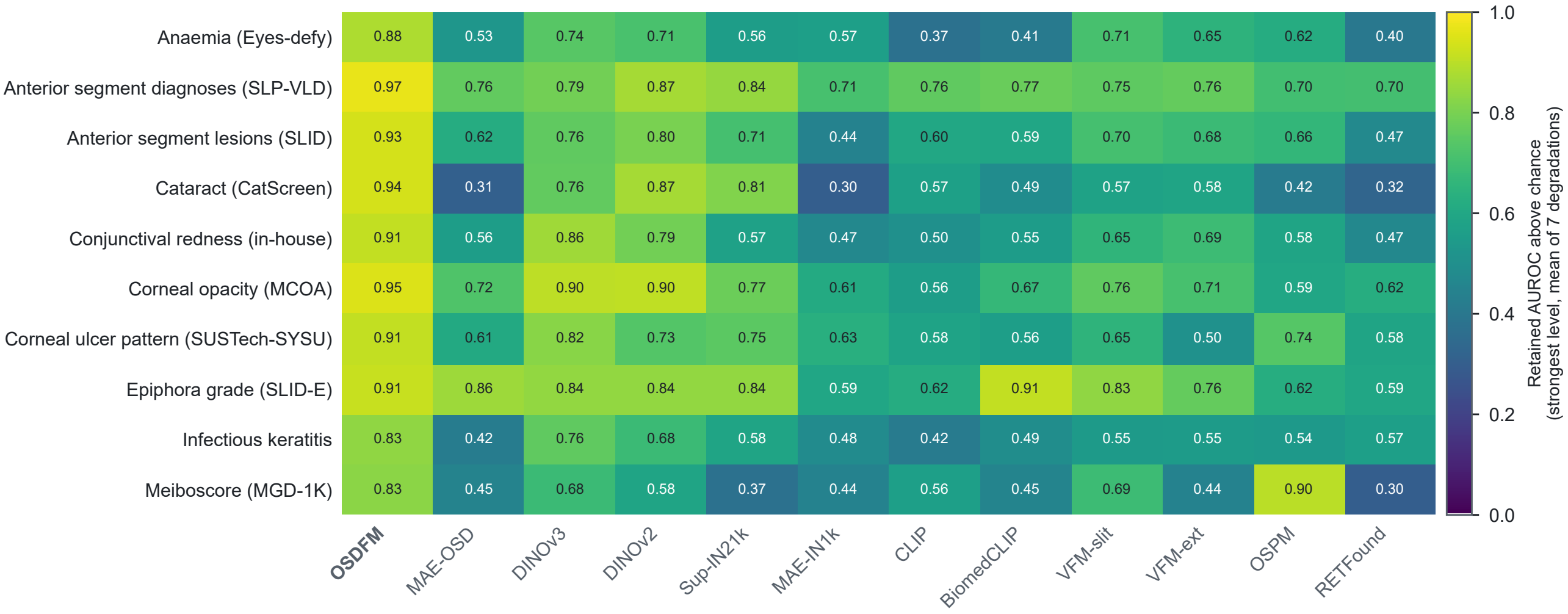

| | **OSDFM** | MAE-OSD | DINOv3 | DINOv2 | Sup-IN21k | MAE-IN1k | CLIP | BiomedCLIP | VFM-slit | VFM-ext | OSPM | RETFound |
|---|---|---|---|---|---|---|---|---|---|---|---|---|
| Anaemia (Eyes-defy) | 0.88 | 0.53 | 0.74 | 0.71 | 0.56 | 0.57 | 0.37 | 0.41 | 0.71 | 0.65 | 0.62 | 0.40 |
| Anterior segment diagnoses (SLP-VLD) | 0.97 | 0.76 | 0.79 | 0.87 | 0.84 | 0.71 | 0.76 | 0.77 | 0.75 | 0.76 | 0.70 | 0.70 |
| Anterior segment lesions (SLID) | 0.93 | 0.62 | 0.76 | 0.80 | 0.71 | 0.44 | 0.60 | 0.59 | 0.70 | 0.68 | 0.66 | 0.47 |
| Cataract (CatScreen) | 0.94 | 0.31 | 0.76 | 0.87 | 0.81 | 0.30 | 0.57 | 0.49 | 0.57 | 0.58 | 0.42 | 0.32 |
| Conjunctival redness (in-house) | 0.91 | 0.56 | 0.86 | 0.79 | 0.57 | 0.47 | 0.50 | 0.55 | 0.65 | 0.69 | 0.58 | 0.47 |
| Corneal opacity (MCOA) | 0.95 | 0.72 | 0.90 | 0.90 | 0.77 | 0.61 | 0.56 | 0.67 | 0.76 | 0.71 | 0.59 | 0.62 |
| Corneal ulcer pattern (SUSTech-SYSU) | 0.91 | 0.61 | 0.82 | 0.73 | 0.75 | 0.63 | 0.58 | 0.56 | 0.65 | 0.50 | 0.74 | 0.58 |
| Epiphora grade (SLID-E) | 0.91 | 0.86 | 0.84 | 0.84 | 0.84 | 0.59 | 0.62 | 0.91 | 0.83 | 0.76 | 0.62 | 0.59 |
| Infectious keratitis | 0.83 | 0.42 | 0.76 | 0.68 | 0.58 | 0.48 | 0.42 | 0.49 | 0.55 | 0.55 | 0.54 | 0.57 |
| Meiboscore (MGD-1K) | 0.83 | 0.45 | 0.68 | 0.58 | 0.37 | 0.44 | 0.56 | 0.45 | 0.69 | 0.44 | 0.90 | 0.30 |



**Supplementary Fig. 3: Robustness to image degradation, per task.** Retained AUROC above chance, $(\text{AUROC}_{\text{degraded}} - 0.5)/(\text{AUROC}_{\text{clean}} - 0.5)$, of linear probes trained on clean images, at the strongest severity and averaged over the seven degradations, for every model and classification task. Main-text Fig. 5b shows the mean over tasks.

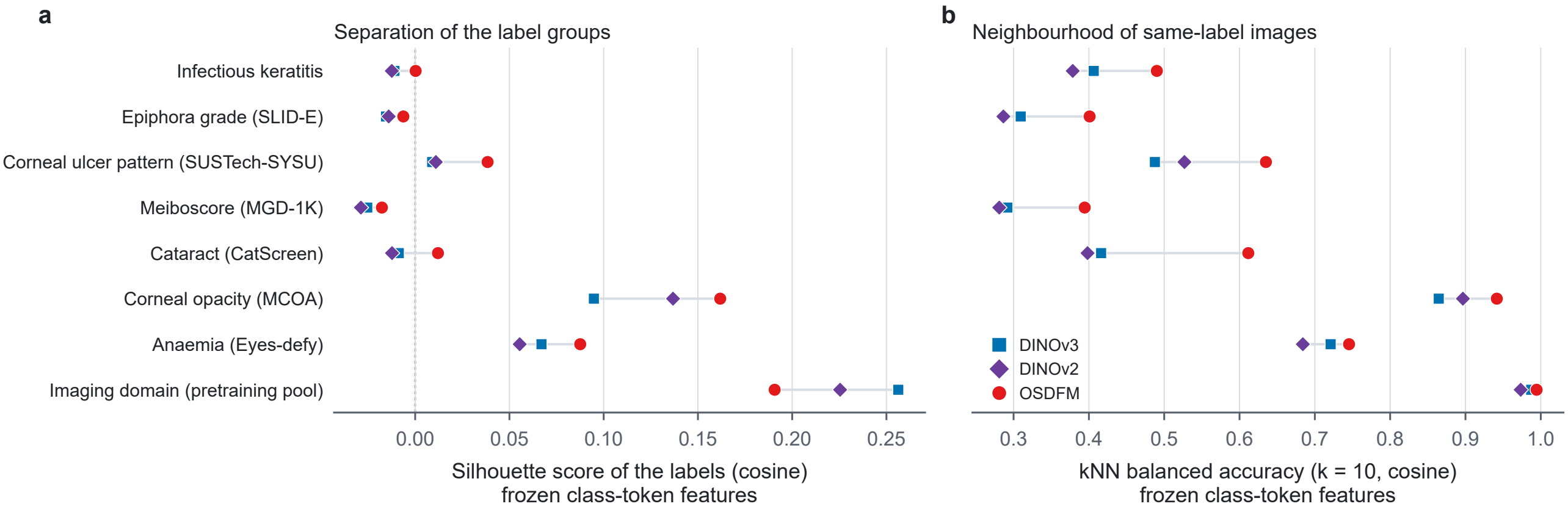


**Supplementary Fig. 4: Organisation of the frozen feature space.** Label structure of the frozen class-token features of DINOv3, DINOv2 and OSDFM for the seven public single-label classification tasks and for the imaging domain of 1,800 pretraining images (the same images as in Supplementary Fig. 5). Features were standardised per dimension. No model was trained on these labels. **a**, Silhouette score of the labels (cosine distance; range $-1$ to 1, values near 0 indicate overlapping classes; dashed line, 0). **b**, Balanced accuracy of a 10-nearest-neighbour classifier (cosine, leave-one-out) in the full feature space.

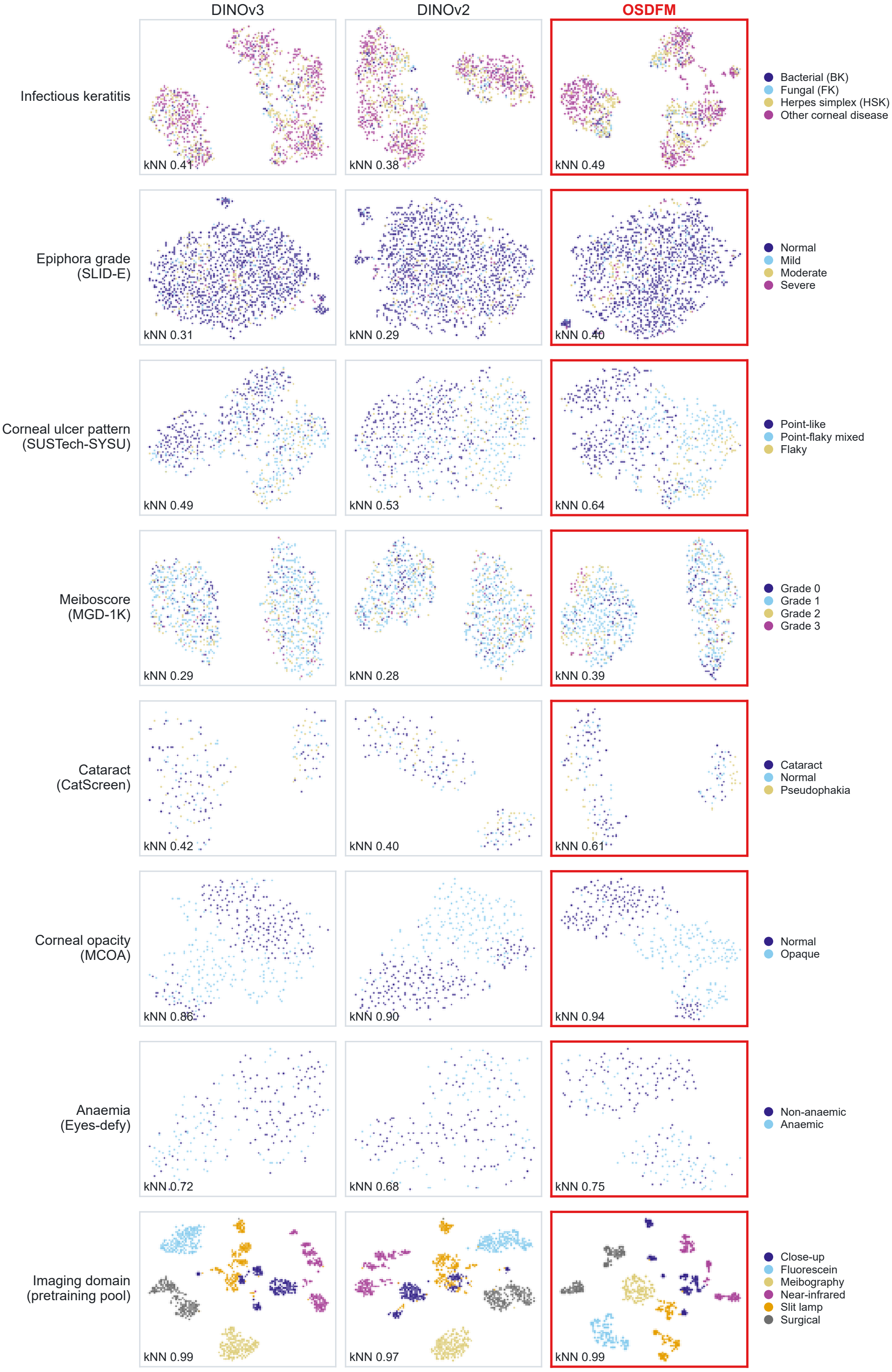


**Supplementary Fig. 5: t-SNE of the frozen class-token features for all evaluated sets.** The seven public single-label classification tasks and 1,800 pretraining images of six imaging domains (300 each: close-up, fluorescein, meibography, near-infrared, slit lamp and surgical; external eye photographs were not included because their web, literature and mixed-clinic sources have no fixed imaging protocol), for DINOv3, DINOv2 and OSDFM (perplexity 30 after projection to 50 principal components; seed 0). Numbers, balanced accuracy of a 10-nearest-neighbour classifier (cosine, leave-one-out) in the full feature space. Up to 1,500 images per task (random subset for larger tasks). Supplementary Fig. 4 compares the silhouette scores and nearest-neighbour accuracies of these sets. MGD-1K meiboscore: Grade 0, no gland loss; Grade 1, loss of less than one third of the gland area; Grade 2, one third to two thirds; Grade 3, more than two thirds.

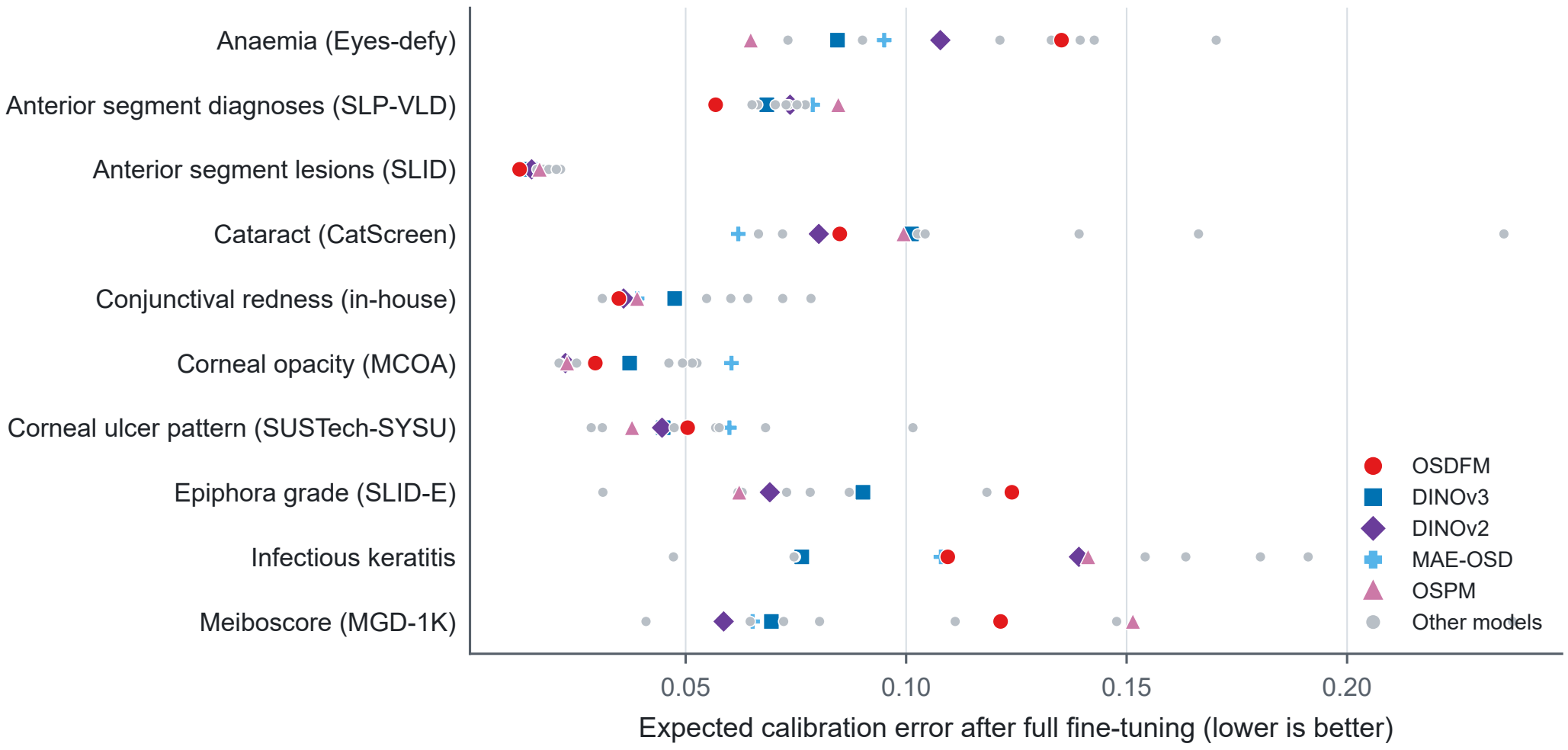


**Supplementary Fig. 6: Calibration after full fine-tuning, per task.** Expected calibration error (15 equal-width bins of the top-label confidence) of the test predictions. Highlighted models in colour; all other comparison models in grey.

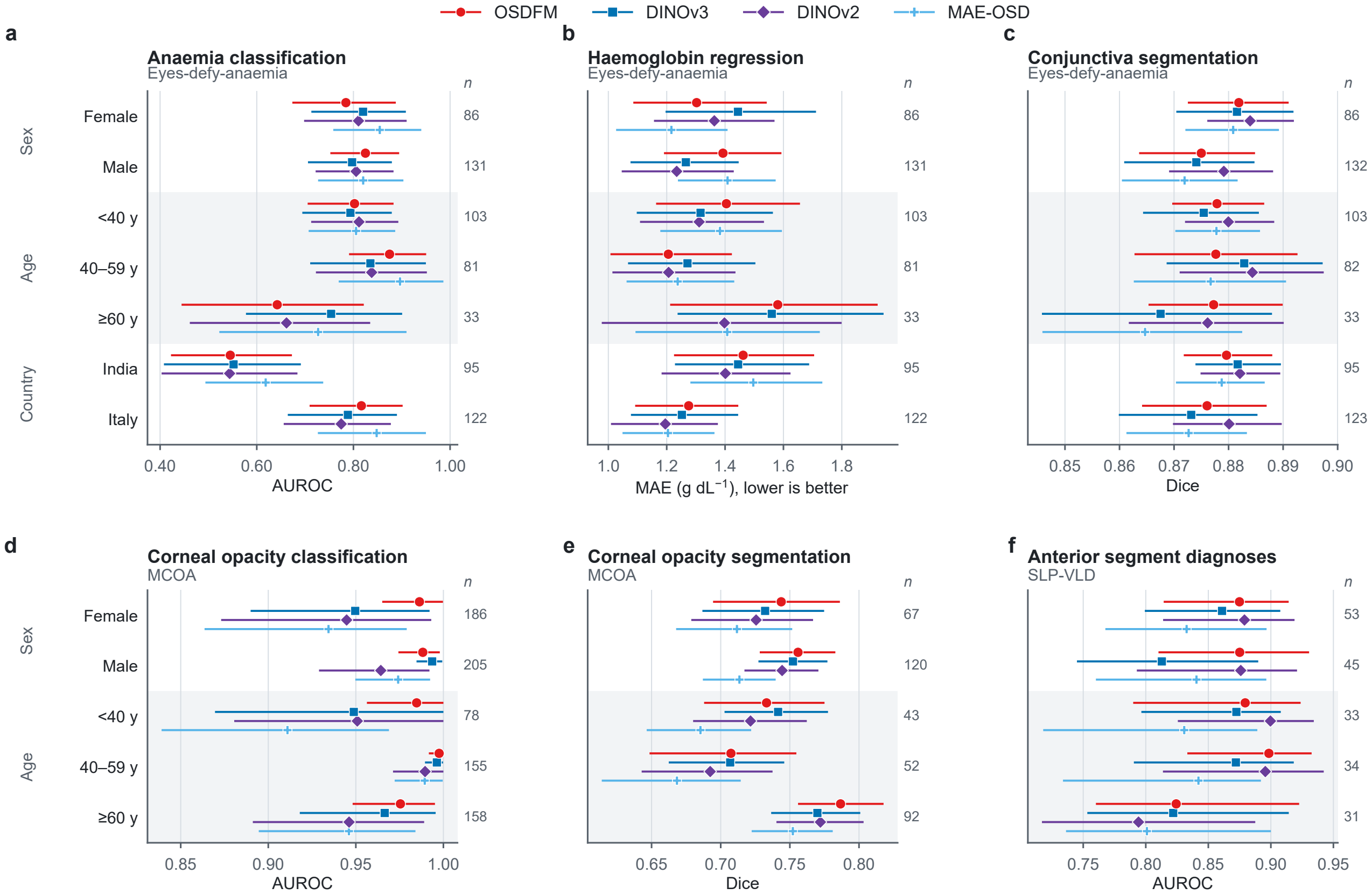


**Supplementary Fig. 7: Performance by subgroup after full fine-tuning.** Test performance of OSDFM, DINOv3, DINOv2 and MAE-OSD within subgroups of sex, age and country, for the tasks that report these attributes. Each panel has its own horizontal axis. Points, estimates; lines, 95% cluster-bootstrap confidence intervals; $n$, test images in the subgroup (in the anaemia dataset each patient contributed one image, so $n$ is also the number of patients). Classification and SLP-VLD, AUROC (for SLP-VLD, mean over the diagnostic labels with both positive and negative images in the subgroup); haemoglobin regression, mean absolute error (lower is better); segmentation, Dice.

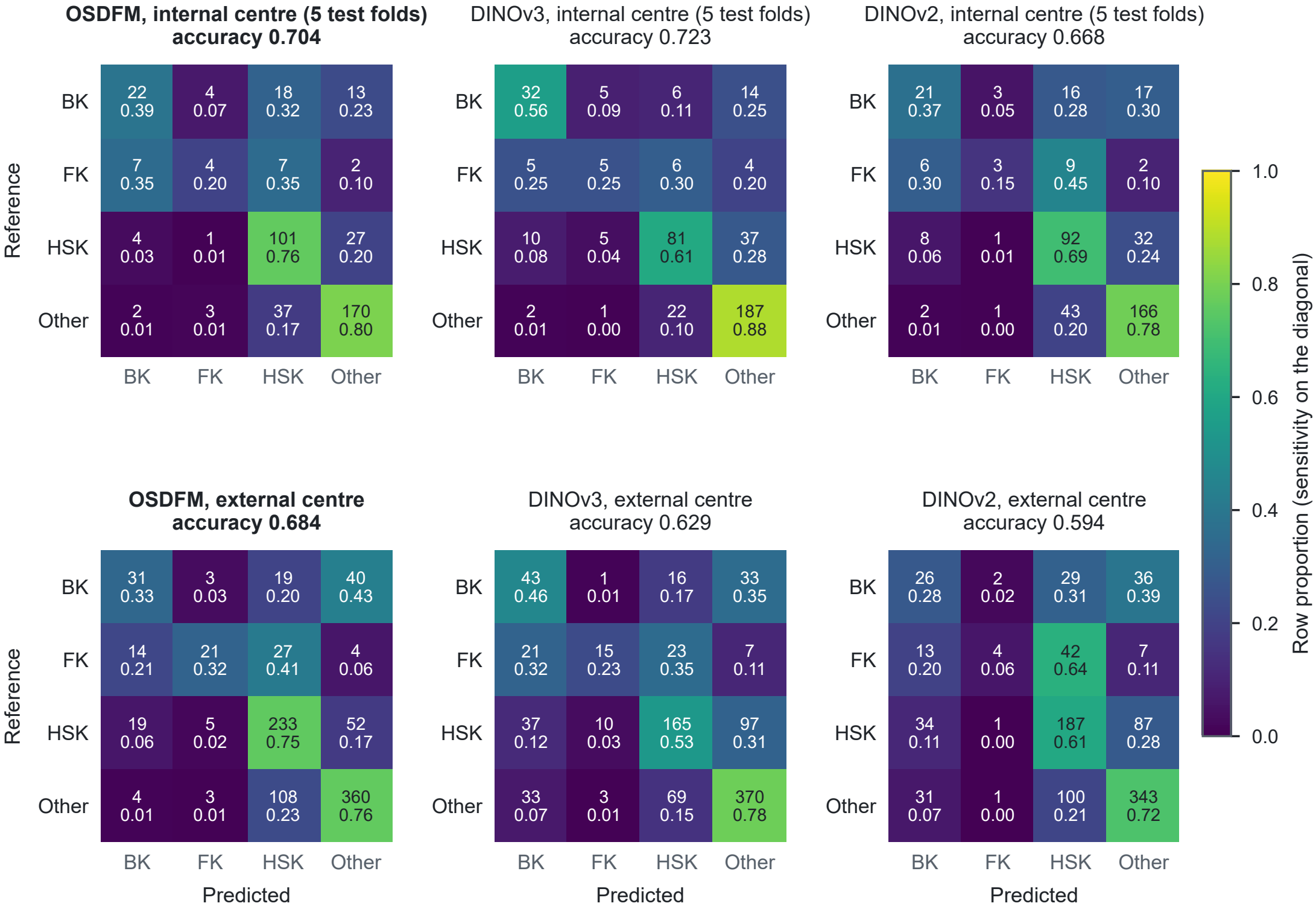


**Supplementary Fig. 8: Confusion matrices for infectious keratitis after full fine-tuning.** Columns, OSDFM, DINOv3 and DINOv2. First row, internal centre (test folds of the five-fold cross-validation pooled); second row, external centre (probabilities averaged over the five fold models). Numbers, image counts and row proportions (sensitivity on the diagonal). BK, bacterial; FK, fungal; HSK, herpes simplex keratitis; Other, other corneal disease. All models confused fungal keratitis mainly with herpes simplex and bacterial keratitis.

**Supplementary Table 1: Classification and regression tasks** (linear probing and full fine-tuning). Images (patients) per task; for infectious keratitis, the internal Aier Guangming centre plus the external Zhejiang Eye Hospital centre. Folds were patient-level unless marked. Primary metrics: macro-averaged one-versus-rest AUROC for classification and multi-label tasks and mean absolute error for haemoglobin. Infectious keratitis: patient identifiers that shared identical or near-duplicate images were merged into patient units (202 internal, 289 external), which defined the folds; 4 internal images filed under two classes were excluded and one duplicated external image was kept once, so the counts differ slightly from the dataset description. SLID-E: 370 of the 2,999 released images had no matching label; patients were counted by file-name prefix. † In-house data. ‡ Supplementary task (provenance or patient identity not fully traceable). § No patient identifiers: folds grouped by near-duplicate clusters (at most 12 images), so scores may be optimistic.

| Task | Dataset | Imaging | Output | Images (patients) | Evaluation |
| --- | --- | --- | --- | --- | --- |
| Infectious keratitis | Multimodal keratitis [1, 2] | Slit lamp (diffuse, slit beam, cobalt blue) | 4 classes (bacterial, fungal, herpes simplex, other corneal disease) | 422 (207) + 943 (316) | 5 patient folds; external centre |
| Corneal ulcer pattern | SUSTech-SYSU [3] | Fluorescein | 3 classes | 712 | 5 folds[§] |
| Corneal opacity | MCOA [4] | Slit lamp | Binary | 391 (299) | 5 patient folds |
| Epiphora grade | SLID-E [5] | Slit lamp | 4 grades | 2,629 (1,491) | Official split |
| Anterior segment diagnoses | SLP-VLD [6] | Slit lamp | 15 labels | 2,226 (983) | Train one centre, test another |
| Anterior segment lesions | SLID [7] | Slit lamp | 13 labels | 2,617 | 5 folds[§] |
| Cataract | CatScreen [8] | Slit lamp | 3 classes | 200 (185) | 5 patient folds |
| Meiboscore | MGD-1K [9] | Infrared meibography | 4 grades (0–3) | 983 | Official split (200 test) |
| Anaemia | Eyes-defy-anemia [10] | Smartphone, palpebral conjunctiva | Binary | 217 (217) | 5 patient folds; Italy → India |
| Haemoglobin | Eyes-defy-anemia | Smartphone, palpebral conjunctiva | Regression ($g\,dL^{-1}$) | 217 (217) | 5 patient folds; Italy → India |
| Conjunctival redness[†] | In-house | External eye photograph | 3 classes | 242 (120) | 5 patient folds |

**Supplementary Table 2: Segmentation tasks** (frozen-backbone segmentation and full fine-tuning). Images (patients) per task; folds were patient-level unless marked. Primary metric: mean per-image Dice over images with a non-empty reference mask. Additional analysis: models trained on MGD-1K evaluated without adaptation on all 172 images of the in-house meibography cohort, which is also the cohort with clinical grading in Fig. 7b of the main text. The 51-image set carries a second, separate set of annotations, and most of its images also appear in the 172-image cohort. † In-house data. ‡ Supplementary task (provenance or patient identity not fully traceable). § No patient identifiers: folds grouped by near-duplicate clusters (at most 12 images), so scores may be optimistic. OSSN, ocular surface squamous neoplasia.

| Task | Dataset | Imaging | Output | Images (patients) | Evaluation |
| --- | --- | --- | --- | --- | --- |
| Cornea and ulcer | SUSTech-SYSU [3] | Fluorescein | 2 structures | 712 | 5 folds§ |
| Keratitis biomarkers | SLIT-Net [11] | Slit lamp (diffuse, cobalt blue) | 8 structures | 266 (133 eyes) | Official 7 folds |
| Keratitis biomarkers | SDCTrans [12] | Slit lamp (diffuse, cobalt blue, slit beam) | Up to 8 biomarkers | 1,855 (166) | 5 patient folds |
| Tear meniscus | Multi-centre [13] | Colour and infrared | 1 structure | 3,432 | 5 folds§; leave one centre out |
| Palpebral conjunctiva | Eyes-defy-anemia [10] | Smartphone | 3 regions | 218 (218) | 5 patient folds; Italy → India |
| Cornea, pupil and opacity | MCOA [4] | Slit lamp | 3 structures | 187 (169) | 5 patient folds |
| Meibomian glands and eyelid | MGD-1K [9]; CAMG [14, 15] | Infrared meibography | 2 structures | 983 + 100 | Official split; paediatric external cohort |
| Conjunctiva, cornea and pupil | SLID [7] | Slit lamp | 3 regions | 2,617 | 5 folds§ |
| Pterygium‡ | Roboflow Universe | Slit lamp / external eye | 1 lesion | 422 | 5 folds§ |
| OSSN‡ | Roboflow Universe | Slit lamp / external eye | 1 lesion | 148 (96) | 5 patient folds |
| Meibomian glands and eyelid† | In-house cohort | Infrared meibography | 2 structures | 172 (53) | 5 patient folds |
| Meibomian glands and eyelid† | In-house subset, second annotation | Infrared meibography | 2 structures | 51 (18) | 5 patient folds |

**Supplementary Table 3: Per-task results, linear probing.** Test-set estimate of the primary metric (folds pooled; the 95% cluster-bootstrap confidence intervals of every cell are given in Supplementary Data 1). Bold, best model of the task; * and †, OSDFM significantly better than DINOv3 and DINOv2 (paired cluster bootstrap, Holm correction within each protocol and comparator over the benchmark tasks). OSDFM-A and OSDFM-B are the stage A and stage B models before weight interpolation. Tasks in the order of Supplementary Tables 1 and 2; † in-house data; ‡ supplementary task; § no patient identifiers (folds grouped by near-duplicate clusters).

| Task | Metric | OSDFM | OSDFM-B | OSDFM-A | MAE-OSD | DINOv3 | DINOv2 | Sup-IN21k | MAE-IN1k | CLIP | BiomedCLIP | VFM-slit | VFM-ext | OSPM | RETFound |
|---|---|---|---|---|---|---|---|---|---|---|---|---|---|---|---|
| Infectious keratitis | AUROC | **0.805***† | 0.785 | 0.782 | 0.719 | 0.723 | 0.728 | 0.702 | 0.708 | 0.743 | 0.744 | 0.705 | 0.750 | 0.763 | 0.658 |
| Corneal ulcer pattern (SUSTech-SYSU)§ | AUROC | 0.891*† | **0.899** | 0.894 | 0.858 | 0.823 | 0.819 | 0.833 | 0.836 | 0.816 | 0.870 | 0.854 | 0.843 | 0.873 | 0.825 |
| Corneal opacity (MCOA) | AUROC | 0.986*† | 0.989 | **0.989** | 0.966 | 0.961 | 0.960 | 0.937 | 0.966 | 0.958 | 0.958 | 0.970 | 0.953 | 0.972 | 0.945 |
| Epiphora grade (SLID-E) | AUROC | **0.939*** | 0.932 | 0.924 | 0.917 | 0.906 | 0.900 | 0.900 | 0.905 | 0.858 | 0.895 | 0.893 | 0.880 | 0.921 | 0.907 |
| Anterior segment diagnoses (SLP-VLD) | AUROC | **0.880***† | 0.871 | 0.869 | 0.809 | 0.833 | 0.790 | 0.761 | 0.739 | 0.763 | 0.810 | 0.823 | 0.871 | 0.857 | 0.761 |
| Anterior segment lesions (SLID)§ | AUROC | **0.977***† | 0.970 | 0.975 | 0.946 | 0.940 | 0.952 | 0.922 | 0.932 | 0.935 | 0.943 | 0.953 | 0.950 | 0.960 | 0.918 |
| Cataract (CatScreen) | AUROC | **0.816***† | 0.799 | 0.777 | 0.675 | 0.709 | 0.711 | 0.686 | 0.687 | 0.661 | 0.725 | 0.792 | 0.707 | 0.758 | 0.729 |
| Meiboscore (MGD-1K) | AUROC | **0.847***† | 0.821 | 0.826 | 0.782 | 0.779 | 0.713 | 0.681 | 0.695 | 0.656 | 0.759 | 0.695 | 0.679 | 0.573 | 0.668 |
| Anaemia (Eyes-defy-anemia) | AUROC | 0.807* | 0.816 | 0.811 | 0.824 | 0.747 | 0.804 | 0.809 | 0.830 | 0.816 | 0.864 | 0.794 | 0.835 | **0.864** | 0.841 |
| Haemoglobin (Eyes-defy-anemia) | MAE↓ | 1.341*† | 1.374 | 1.362 | 1.295 | 1.590 | 1.566 | 1.511 | 1.386 | 1.498 | 1.410 | 1.489 | 1.448 | 1.310 | **1.234** |
| Conjunctival redness (in-house)† | AUROC | **0.899***† | 0.890 | 0.896 | 0.838 | 0.811 | 0.825 | 0.844 | 0.801 | 0.874 | 0.808 | 0.866 | 0.833 | 0.801 | 0.764 |
| *Additional test sets (not ranked)* | | | | | | | | | | | | | | | |
| Infectious keratitis, external centre | AUROC | **0.780** | 0.776 | 0.775 | 0.666 | 0.640 | 0.642 | 0.610 | 0.584 | 0.644 | 0.710 | 0.700 | 0.708 | 0.704 | 0.659 |

**Supplementary Table 4: Per-task results, frozen-backbone segmentation.** Test-set estimate of the primary metric (folds pooled; the 95% cluster-bootstrap confidence intervals of every cell are given in Supplementary Data 1). Bold, best model of the task; $^{*}$ and $^{\dagger}$, OSDFM significantly better than DINOv3 and DINOv2 (paired cluster bootstrap, Holm correction within each protocol and comparator over the benchmark tasks). OSDFM-A and OSDFM-B are the stage A and stage B models before weight interpolation. Tasks in the order of Supplementary Tables 1 and 2; † in-house data; ‡ supplementary task; § no patient identifiers (folds grouped by near-duplicate clusters).

| Task | Metric | OSDFM | OSDFM-B | OSDFM-A | MAE-OSD | DINOv3 | DINOv2 | Sup-IN21k | MAE-IN1k | CLIP | BiomedCLIP | VFM-slit | VFM-ext | OSPM | RETFound |
| --- | --- | --- | --- | --- | --- | --- | --- | --- | --- | --- | --- | --- | --- | --- | --- |
| Cornea and ulcer (SUSTech-SYSU)$^{\S}$ | Dice | 0.877$^{*\dagger}$ | **0.880** | 0.877 | 0.867 | 0.865 | 0.867 | 0.860 | 0.858 | 0.865 | 0.853 | 0.854 | 0.851 | 0.864 | 0.858 |
| Keratitis biomarkers (SLIT-Net) | Dice | 0.803 | **0.805** | 0.794 | 0.773 | 0.788 | 0.794 | 0.746 | 0.764 | 0.751 | 0.736 | 0.747 | 0.753 | 0.774 | 0.755 |
| Keratitis biomarkers (SDCTrans) | Dice | **0.675**$^{*\dagger}$ | 0.666 | 0.666 | 0.624 | 0.646 | 0.654 | 0.611 | 0.610 | 0.618 | 0.603 | 0.613 | 0.618 | 0.610 | 0.576 |
| Tear meniscus$^{\S}$ | Dice | 0.877$^{*}$ | 0.876 | 0.875 | **0.878** | 0.875 | 0.877 | 0.869 | 0.877 | 0.872 | 0.867 | 0.873 | 0.872 | 0.876 | 0.878 |
| Palpebral conjunctiva (Eyes-defy-anemia) | Dice | **0.871** | 0.871 | 0.870 | 0.871 | 0.868 | 0.871 | 0.866 | 0.867 | 0.868 | 0.864 | 0.868 | 0.867 | 0.868 | 0.869 |
| Cornea, pupil and opacity (MCOA) | Dice | 0.725 | 0.724 | 0.724 | 0.706 | 0.724 | **0.733** | 0.706 | 0.696 | 0.711 | 0.697 | 0.715 | 0.712 | 0.709 | 0.698 |
| Meibomian glands and eyelid (MGD-1K) | Dice | 0.880 | 0.880 | 0.879 | 0.881 | 0.879 | **0.883** | 0.871 | 0.878 | 0.872 | 0.872 | 0.873 | 0.873 | 0.873 | 0.872 |
| Conjunctiva, cornea and pupil (SLID)$^{\S}$ | Dice | 0.956$^{*\dagger}$ | **0.957** | 0.956 | 0.951 | 0.952 | 0.950 | 0.946 | 0.948 | 0.949 | 0.944 | 0.949 | 0.951 | 0.954 | 0.945 |
| Pterygium$^{\ddagger}$ | Dice | **0.849**$^{*}$ | 0.847 | 0.846 | 0.836 | 0.830 | 0.841 | 0.828 | 0.831 | 0.829 | 0.812 | 0.830 | 0.829 | 0.835 | 0.814 |
| OSSN$^{\ddagger}$ | Dice | **0.687**$^{*\dagger}$ | 0.667 | 0.681 | 0.594 | 0.642 | 0.636 | 0.580 | 0.552 | 0.590 | 0.544 | 0.569 | 0.578 | 0.541 | 0.506 |
| Meibomian glands and eyelid (in-house cohort)$^{\dagger}$ | Dice | 0.768 | 0.768 | 0.764 | 0.764 | 0.769 | **0.769** | 0.746 | 0.748 | 0.752 | 0.743 | 0.750 | 0.754 | 0.748 | 0.741 |
| Meibomian glands and eyelid (in-house, second annotation)$^{\dagger}$ | Dice | 0.809 | 0.804 | 0.804 | 0.802 | 0.802 | **0.811** | 0.783 | 0.777 | 0.782 | 0.776 | 0.781 | 0.781 | 0.772 | 0.779 |
| *Additional test sets (not ranked)* | | | | | | | | | | | | | | | |
| Meibomian glands and eyelid, external CAMG cohort | Dice | 0.768 | 0.762 | 0.755 | 0.778 | 0.776 | **0.779** | 0.772 | 0.774 | 0.777 | 0.777 | 0.772 | 0.767 | 0.771 | 0.767 |
| Meibomian glands and eyelid, MGD-1K → in-house cohort$^{\dagger}$ | Dice | 0.741 | **0.742** | 0.738 | 0.733 | 0.741 | 0.733 | 0.688 | 0.693 | 0.698 | 0.679 | 0.692 | 0.710 | 0.641 | 0.561 |

**Supplementary Table 5: Per-task results, full fine-tuning.** Test-set estimate of the primary metric (folds pooled; the 95% cluster-bootstrap confidence intervals of every cell are given in Supplementary Data 1). Bold, best model of the task; $^{*}$ and $^{\dagger}$, OSDFM significantly better than DINOv3 and DINOv2 (paired cluster bootstrap, Holm correction within each protocol and comparator over the benchmark tasks). OSDFM-A and OSDFM-B are the stage A and stage B models before weight interpolation. Tasks in the order of Supplementary Tables 1 and 2; † in-house data; ‡ supplementary task; § no patient identifiers (folds grouped by near-duplicate clusters).

| Task | Metric | OSDFM | OSDFM-B | OSDFM-A | MAE-OSD | DINOv3 | DINOv2 | Sup-IN21k | MAE-IN1k | CLIP | BiomedCLIP | VFM-slit | VFM-ext | OSPM | RETFound |
|---|---|---|---|---|---|---|---|---|---|---|---|---|---|---|---|
| Infectious keratitis | AUROC | **0.864**$^{\dagger}$ | 0.832 | 0.835 | 0.817 | 0.862 | 0.793 | 0.754 | 0.749 | 0.712 | 0.780 | 0.782 | 0.749 | 0.806 | 0.711 |
| Corneal ulcer pattern (SUSTech-SYSU)$^{\S}$ | AUROC | 0.915 | 0.899 | 0.921 | 0.900 | **0.940** | 0.932 | 0.917 | 0.922 | 0.909 | 0.897 | 0.871 | 0.890 | 0.913 | 0.897 |
| Corneal opacity (MCOA) | AUROC | **0.988** | 0.984 | 0.982 | 0.959 | 0.975 | 0.962 | 0.965 | 0.959 | 0.973 | 0.947 | 0.971 | 0.970 | 0.978 | 0.936 |
| Epiphora grade (SLID-E) | AUROC | 0.971 | 0.961 | 0.963 | 0.966 | 0.973 | **0.976** | 0.965 | 0.966 | 0.972 | 0.957 | 0.928 | 0.937 | 0.959 | 0.930 |
| Anterior segment diagnoses (SLP-VLD) | AUROC | 0.879 | 0.886 | **0.888** | 0.849 | 0.848 | 0.880 | 0.813 | 0.834 | 0.875 | 0.833 | 0.851 | 0.873 | 0.877 | 0.793 |
| Anterior segment lesions (SLID)$^{\S}$ | AUROC | **0.990**$^{\dagger}$ | 0.988 | 0.987 | 0.984 | 0.986 | 0.982 | 0.983 | 0.980 | 0.976 | 0.972 | 0.963 | 0.968 | 0.980 | 0.969 |
| Cataract (CatScreen) | AUROC | **0.854**$^{\dagger}$ | 0.816 | 0.825 | 0.813 | 0.816 | 0.752 | 0.788 | 0.761 | 0.742 | 0.783 | 0.813 | 0.800 | 0.822 | 0.778 |
| Meiboscore (MGD-1K) | AUROC | 0.899 | 0.909 | 0.879 | 0.916 | 0.901 | **0.919** | 0.832 | 0.897 | 0.854 | 0.862 | 0.791 | 0.866 | 0.581 | 0.836 |
| Anaemia (Eyes-defy-anemia) | AUROC | 0.822 | 0.813 | 0.810 | 0.854 | 0.828 | 0.823 | 0.832 | 0.780 | 0.745 | 0.816 | 0.779 | 0.782 | **0.876** | 0.825 |
| Haemoglobin (Eyes-defy-anemia) | MAE↓ | 1.357 | 1.433 | 1.457 | 1.332 | 1.336 | 1.285 | 1.327 | 1.349 | **1.250** | 1.324 | 1.381 | 1.355 | 1.263 | 1.259 |
| Conjunctival redness (in-house)$^{\dagger}$ | AUROC | 0.939 | 0.937 | 0.933 | 0.936 | **0.955** | 0.943 | 0.918 | 0.938 | 0.871 | 0.907 | 0.922 | 0.906 | 0.904 | 0.882 |
| Cornea and ulcer (SUSTech-SYSU)$^{\S}$ | Dice | 0.892 | 0.893 | 0.891 | 0.887 | 0.889 | **0.893** | 0.877 | 0.884 | 0.882 | 0.867 | 0.871 | 0.867 | 0.874 | 0.873 |
| Keratitis biomarkers (SLIT-Net) | Dice | 0.793 | 0.793 | 0.789 | 0.782 | 0.793 | **0.806** | 0.757 | 0.784 | 0.757 | 0.734 | 0.748 | 0.748 | 0.765 | 0.762 |
| Keratitis biomarkers (SDCTrans) | Dice | 0.699 | **0.700** | 0.695 | 0.693 | 0.699 | 0.690 | 0.672 | 0.684 | 0.675 | 0.657 | 0.661 | 0.673 | 0.670 | 0.652 |
| Tear meniscus$^{\S}$ | Dice | 0.882 | 0.881 | 0.880 | 0.883 | 0.884 | **0.885** | 0.878 | 0.884 | 0.882 | 0.875 | 0.876 | 0.878 | 0.879 | 0.880 |
| Palpebral conjunctiva (Eyes-defy-anemia) | Dice | 0.878 | 0.876 | 0.876 | 0.875 | 0.877 | **0.881** | 0.867 | 0.874 | 0.872 | 0.865 | 0.867 | 0.865 | 0.870 | 0.867 |
| Cornea, pupil and opacity (MCOA) | Dice | **0.752** | 0.741 | 0.738 | 0.713 | 0.745 | 0.738 | 0.724 | 0.707 | 0.720 | 0.699 | 0.728 | 0.724 | 0.699 | 0.704 |
| Meibomian glands and eyelid (MGD-1K) | Dice | 0.883$^{*}$ | 0.883 | 0.883 | 0.885 | 0.879 | **0.888** | 0.877 | 0.883 | 0.877 | 0.871 | 0.875 | 0.877 | 0.873 | 0.874 |
| Conjunctiva, cornea and pupil (SLID)$^{\S}$ | Dice | 0.961$^{*\dagger}$ | **0.962** | **0.962** | 0.959 | 0.960 | 0.959 | 0.957 | 0.957 | 0.958 | 0.953 | 0.956 | 0.959 | 0.956 | 0.952 |
| Pterygium$^{\ddagger}$ | Dice | 0.867 | 0.860 | 0.860 | 0.863 | 0.868 | **0.871** | 0.856 | 0.860 | 0.858 | 0.853 | 0.852 | 0.854 | 0.851 | 0.845 |
| OSSN$^{\ddagger}$ | Dice | **0.740** | 0.731 | 0.727 | 0.680 | 0.705 | 0.733 | 0.638 | 0.624 | 0.622 | 0.587 | 0.607 | 0.620 | 0.569 | 0.542 |
| Meibomian glands and eyelid (in-house cohort)$^{\dagger}$ | Dice | 0.779 | 0.778 | 0.775 | 0.775 | 0.773 | **0.781** | 0.755 | 0.766 | 0.753 | 0.748 | 0.759 | 0.757 | 0.751 | 0.751 |
| Meibomian glands and eyelid (in-house, second annotation)$^{\dagger}$ | Dice | **0.809** | 0.803 | 0.804 | 0.794 | 0.799 | 0.807 | 0.785 | 0.769 | 0.789 | 0.767 | 0.779 | 0.786 | 0.771 | 0.759 |
| *Additional test sets (not ranked)* | | | | | | | | | | | | | | | |
| Infectious keratitis, external centre | AUROC | **0.810** | 0.804 | 0.800 | 0.758 | 0.774 | 0.731 | 0.678 | 0.695 | 0.686 | 0.710 | 0.693 | 0.726 | 0.722 | 0.655 |
| Meibomian glands and eyelid, external CAMG cohort | Dice | 0.779 | 0.777 | 0.778 | 0.782 | 0.777 | **0.784** | 0.781 | 0.781 | 0.780 | 0.780 | 0.779 | 0.779 | 0.776 | 0.776 |
| Meibomian glands and eyelid, MGD-1K → in-house cohort$^{\dagger}$ | Dice | 0.766 | 0.762 | 0.762 | 0.767 | 0.765 | **0.771** | 0.757 | 0.767 | 0.760 | 0.728 | 0.742 | 0.746 | 0.684 | 0.665 |

**Supplementary Table 6: Full fine-tuning with 1%, 10% and 100% of the training labels.** Test AUROC (MAE for haemoglobin, lower is better), mean of three random label subsets at 1% and 10%; 100%, fine-tuning with all labels (confidence intervals in Supplementary Data 1). $^{*}$ and $^{\dagger}$, OSDFM significantly better than DINOv3 and DINOv2; $^{\ddagger}$, OSDFM significantly worse than DINOv3, DINOv2 or MAE-OSD (paired cluster bootstrap, Holm correction within each label fraction and comparator). Markers are given for 1% and 10% only; for 100%, see Supplementary Table 5. OSDFM-B, stage B model before weight interpolation.

| Task | Labels | OSDFM | OSDFM-B | DINOv3 | DINOv2 | MAE-OSD |
|---|---|---|---|---|---|---|
| Infectious keratitis | 1% | 0.586 | 0.589 | 0.552 | 0.532 | 0.529 |
| Infectious keratitis | 10% | $0.714^{*\dagger}$ | 0.695 | 0.640 | 0.555 | 0.601 |
| Infectious keratitis | 100% | 0.864 | 0.832 | 0.862 | 0.793 | 0.817 |
| Corneal ulcer pattern (SUSTech-SYSU)$^{\S}$ | 1% | $0.722^{*\dagger}$ | 0.735 | 0.663 | 0.650 | 0.684 |
| Corneal ulcer pattern (SUSTech-SYSU)$^{\S}$ | 10% | $0.849^{*\dagger}$ | 0.841 | 0.805 | 0.697 | 0.804 |
| Corneal ulcer pattern (SUSTech-SYSU)$^{\S}$ | 100% | 0.915 | 0.899 | 0.940 | 0.932 | 0.900 |
| Corneal opacity (MCOA) | 1% | $0.797^{*\dagger}$ | 0.810 | 0.647 | 0.584 | 0.743 |
| Corneal opacity (MCOA) | 10% | $0.963^{*\dagger}$ | 0.967 | 0.874 | 0.785 | 0.949 |
| Corneal opacity (MCOA) | 100% | 0.988 | 0.984 | 0.975 | 0.962 | 0.959 |
| Epiphora grade (SLID-E) | 1% | $0.771^{\dagger}$ | 0.686 | 0.759 | 0.578 | 0.710 |
| Epiphora grade (SLID-E) | 10% | 0.927 | 0.912 | 0.939 | 0.915 | 0.935 |
| Epiphora grade (SLID-E) | 100% | 0.971 | 0.961 | 0.973 | 0.976 | 0.966 |
| Anterior segment diagnoses (SLP-VLD) | 1% | $0.622^{*\dagger}$ | 0.631 | 0.505 | 0.491 | 0.568 |
| Anterior segment diagnoses (SLP-VLD) | 10% | $0.800^{*\dagger}$ | 0.801 | 0.694 | 0.692 | 0.663 |
| Anterior segment diagnoses (SLP-VLD) | 100% | 0.879 | 0.886 | 0.848 | 0.880 | 0.849 |
| Anterior segment lesions (SLID)$^{\S}$ | 1% | $0.672^{*\dagger}$ | 0.696 | 0.580 | 0.553 | 0.585 |
| Anterior segment lesions (SLID)$^{\S}$ | 10% | $0.938^{*\dagger}$ | 0.941 | 0.884 | 0.880 | 0.876 |
| Anterior segment lesions (SLID)$^{\S}$ | 100% | 0.990 | 0.988 | 0.986 | 0.982 | 0.984 |
| Cataract (CatScreen) | 1% | 0.533 | 0.536 | 0.508 | 0.538 | 0.541 |
| Cataract (CatScreen) | 10% | $0.587^{\dagger}$ | 0.588 | 0.537 | 0.520 | 0.561 |
| Cataract (CatScreen) | 100% | 0.854 | 0.816 | 0.816 | 0.752 | 0.813 |
| Meiboscore (MGD-1K) | 1% | $0.542^{*}$ | 0.561 | 0.459 | 0.503 | 0.546 |
| Meiboscore (MGD-1K) | 10% | $0.786^{*\dagger}$ | 0.768 | 0.579 | 0.532 | 0.723 |
| Meiboscore (MGD-1K) | 100% | 0.899 | 0.909 | 0.901 | 0.919 | 0.916 |
| Anaemia (Eyes-defy-anemia) | 1% | $0.605^{*\dagger}$ | 0.647 | 0.544 | 0.527 | 0.590 |
| Anaemia (Eyes-defy-anemia) | 10% | $0.758^{*\dagger}$ | 0.759 | 0.653 | 0.575 | 0.766 |
| Anaemia (Eyes-defy-anemia) | 100% | 0.822 | 0.813 | 0.828 | 0.823 | 0.854 |
| Haemoglobin (Eyes-defy-anemia) | 1% | 2.052 | 2.121 | 2.057 | 2.000 | 2.037 |
| Haemoglobin (Eyes-defy-anemia) | 10% | $1.762^{\ddagger}$ | 1.797 | 1.795 | 1.884 | 1.581 |
| Haemoglobin (Eyes-defy-anemia) | 100% | 1.357 | 1.433 | 1.336 | 1.285 | 1.332 |
| Conjunctival redness (in-house)$^{\dagger}$ | 1% | $0.695^{*\dagger}$ | 0.649 | 0.554 | 0.587 | 0.636 |
| Conjunctival redness (in-house)$^{\dagger}$ | 10% | $0.729^{\dagger}$ | 0.683 | 0.656 | 0.568 | 0.649 |
| Conjunctival redness (in-house)$^{\dagger}$ | 100% | 0.939 | 0.937 | 0.955 | 0.943 | 0.936 |

**Supplementary Table 7: Reader-study cases.** Keratitis: one slit-lamp image per patient from the external Zhejiang Eye Hospital centre (never used for training or model selection). Meibography: images of the official MGD-1K test set, stratified by the reference meiboscore (mean of two experts' three readings, rounded with halves rounded up; all six readings were available and agreed for 25 of the 100 images). AI alone: number of cases on which the top-1 prediction of OSDFM shown to the readers in phase 2 was correct (proportion; QWK, quadratic weighted kappa with the reference).

| Task | Reference class | Cases | AI alone correct |
|---|---|---|---|
| Keratitis | Bacterial | 25 | 13 |
| | Fungal | 24 | 6 |
| | Herpes simplex | 25 | 18 |
| | Other corneal disease | 25 | 17 |
| | Total | 99 | 54 (0.545) |
| Meibography | Meiboscore 0 | 15 | |
| | Meiboscore 1 | 67 | |
| | Meiboscore 2 | 13 | |
| | Meiboscore 3 | 5 | |
| | Total | 100 | 71 (0.710; QWK 0.657) |

**Supplementary Table 8: Stage A ablations (30 epochs), linear probing.** Mean test AUROC over the 10 classification tasks, mean AUROC difference of the full configuration minus the ablation over the same tasks, and the number of tasks out of 11 (including haemoglobin regression) on which the full configuration was significantly better / not significantly different / significantly worse (paired cluster bootstrap, Holm correction within each variant across its 11 tasks, 176 comparisons in total). The no-nearest-5 variant was also compared with the full configuration in frozen-backbone segmentation (0/12/0) and full fine-tuning (0/22/1; the full configuration was worse only on OSSN segmentation, Dice 0.706 versus 0.733), with Holm correction within each protocol.

| Variant | Mean score | Full − variant | B/N/W |
| --- | --- | --- | --- |
| Full stage A configuration (reference) | 0.866 | – | – |
| 10% of images, whole source units | 0.839 | +0.027 | 3/8/0 |
| Initialised from VisionFM external eye | 0.843 | +0.023 | 2/9/0 |
| 25% of images, whole source units | 0.845 | +0.021 | 2/9/0 |
| Initialised from BiomedCLIP | 0.849 | +0.016 | 1/10/0 |
| Gram anchoring to DINOv3 in stage A | 0.851 | +0.014 | 2/9/0 |
| Sinkhorn–Knopp per imaging domain and Gram anchoring to DINOv3 | 0.854 | +0.011 | 1/10/0 |
| No relevance weighting | 0.857 | +0.009 | 0/11/0 |
| Square crops only (no aspect-ratio buckets) | 0.857 | +0.009 | 0/11/0 |
| No domain balancing (relevance weights kept) | 0.857 | +0.009 | 0/11/0 |
| No-nearest-5 (most similar 5% of the pool removed) | 0.860 | +0.006 | 0/11/0 |
| Sinkhorn–Knopp centring per imaging domain | 0.861 | +0.005 | 1/10/0 |
| No neighbouring-frame positives | 0.861 | +0.004 | 1/10/0 |
| Random 10% of images | 0.863 | +0.003 | 0/11/0 |
| Random 50% of images | 0.865 | +0.001 | 0/11/0 |
| Standard augmentation (no ophthalmic augmentation) | 0.867 | -0.001 | 0/11/0 |
| Random 25% of images | 0.869 | -0.004 | 0/11/0 |

**Supplementary Table 9: Choice of the interpolation weight on validation data.** Mean validation score over tasks and mean rank among the eight models shown (validation sets only) for each protocol; $\alpha$ is the weight of the stage B model ($\theta_{\mathrm{B}}$, stage B teacher after epoch 20; $\theta = \alpha\,\theta_{\mathrm{B}} + (1 - \alpha)\,\theta_{\mathrm{DINOv3}}$). The weight with the best mean rank over the three protocols ($\alpha = 0.7$, bold) was chosen before any test result of the interpolated models was inspected.

| | Linear probing | | Frozen segmentation | | Full fine-tuning | |
| --- | --- | --- | --- | --- | --- | --- |
| $\alpha$ | Score | Rank | Score | Rank | Score | Rank |
| 0.00 (DINOv3) | 0.609 | 8.0 | 0.810 | 7.7 | 0.782 | 6.0 |
| 0.25 | 0.654 | 6.7 | 0.816 | 6.5 | 0.787 | 4.5 |
| 0.50 | 0.681 | 4.4 | 0.821 | 3.9 | 0.787 | 3.6 |
| 0.60 | 0.685 | 3.3 | 0.821 | 2.8 | 0.783 | 3.8 |
| **0.70** | 0.686 | 2.3 | 0.822 | 3.1 | 0.784 | 3.3 |
| 0.80 | 0.685 | 2.6 | 0.820 | 4.0 | 0.784 | 3.7 |
| 0.90 | 0.680 | 3.4 | 0.821 | 3.4 | 0.781 | 5.0 |
| 1.00 (stage B, no interpolation) | 0.671 | 5.3 | 0.819 | 4.6 | 0.781 | 6.1 |

**Supplementary Table 10: Comparison with published task-specific models on the same public datasets (indicative only).** Published values are taken from the cited papers (location in parentheses). Protocols differ: most published models used random image-level splits, whereas OSDFM used one fine-tuning recipe for all tasks, patient-level or near-duplicate-grouped folds and per-image Dice over images with a non-empty reference mask (Methods). “Partly”, same images or metric but differences that can shift the value; “No”, not comparable. No published results on the same data were found for SLID-E, SLP-VLD, pterygium, OSSN, MCOA classification and SLID region segmentation. FT, full fine-tuning; FS, frozen-backbone segmentation; CV, cross-validation; WL/BL, white/blue light; SI, stromal infiltrate; WBC, white blood cell border; ED, epithelial defect.

| Task | Metric | Published model | Published value | Their protocol | OSDFM (ours) | Comparable? |
|---|---|---|---|---|---|---|
| Meiboscore (MGD-1K) | Accuracy | ResNet34 encoder–decoder [9] | 0.730 (abstract) | Same 200 held-out images, 189 gradable | 0.750 (FT; all 200) | Partly: same images and metric; they excluded 11 ungradable images |
| Glands (MGD-1K) | Gland IoU | As above [9] | 0.676 (Fig. 11) | Same 200 images, mean per-image IoU | Dice 0.793 (FT), 0.789 (FS) | Partly: same images, IoU vs Dice |
| Glands (CAMG) | Gland Dice | U-Net [14] | 0.897 (Table 2) | 5-fold CV on CAMG, in-domain training | 0.650 (FT, trained on MGD-1K only) | No: in-domain training vs our zero-shot external test |
| MK biomarkers (SLIT-Net) | Per-image Dice | SLIT-Net [11] / SDCTrans [12] | WL limbus 0.95 / 0.98; reflex 0.76 / 0.80; SI 0.66 / 0.76; WBC 0.62 / 0.65; BL ED 0.77 / 0.81 | 133 eyes, 7-fold CV by eye; absent biomarker correctly predicted scored as 1 | Limbus 0.981; reflex 0.778; SI 0.778; WBC 0.826; ED 0.854 (FT) | Partly: same eyes and folds; we average only over images with the biomarker (closest for the limbus, present in every image) |
| MK biomarkers (SDCTrans) | Per-image Dice | SDCTrans [12] | ED (BL) 0.850; hypopyon 0.887; SI 0.702; pupil 0.817 (Tables 2–3) | 4-fold patient-level CV, one model per light type, inside a detected limbus box | ED 0.814; hypopyon 0.714; SI 0.761; pupil 0.838 (FT) | No: other folds, per-light models, empty-mask handling not stated |
| Ulcer (SUSTech-SYSU) | Ulcer Dice | Semi-MsST-GAN / U-Net [16] | 0.909 / 0.873 (Table 2) | 354 images, random image-level 4-fold CV, 512×512, plus 358 unlabelled images | 0.823 (FT), 0.799 (Fr) | Partly: same images and metric; random folds can put near-duplicates in training and test |
| Ulcer pattern (SUSTech-SYSU) | Accuracy | Cascaded SVM [17] | 0.922 (Sec. 4.1) | Single 70/30 split, augmentation before splitting | 0.841 (FT; AUROC 0.915) | No: augmented copies of test images in training |
| Opacity (MCOA) | Opacity Dice | MEGANET / R34UNet [4] | 0.709 / 0.644 (Table 6) | Random 5-fold CV (patient level not stated) | 0.733 (FT), 0.692 (FS) | Partly: same images and target, other folds |
| Cornea, pupil (MCOA) | Dice | MEGANET [4] | 0.976; 0.946 (Table 6) | As above | 0.712; 0.809 (FT) | No: our masks exclude the pupil and opacity from the cornea |
| Tear meniscus | F1 / MIoU | U-Net [13] | 0.922 / 0.928 (Table 3) | Random image-level 5:2:3 split, colour and infrared together | Dice 0.882 (FT), 0.877 (FS) | No: other split; MIoU likely includes background |
| Infectious keratitis | Accuracy | KeraFusionNet [2] | Internal 0.874; external 0.835 (Tables 2–3) | 5 classes incl. healthy, single eye-level split, centres reversed | Internal 0.704, external 0.644 (FT; AUROC 0.864, 0.810) | No: 4 vs 5 classes, centres reversed |
| Lesions (SLID) | mAP | YOLOv8 [7] | 0.873 (image-level split); 0.736 (patient-level) | Single-lesion images, 8:1:1 split, box detection | AUROC 0.990 (FT, multi-label) | No: detection vs image-level classification |
| Anaemia (Eyes-defy-anemia) | Accuracy | ViT [18] | 0.985 (Table 2) | Single 80/20 split, flipped copies added before splitting | 0.719 (FT; AUROC 0.822) | No: augmented copies of test images in training |
| Diagnosis (CatScreen) | – | CatScreen benchmark | – | Full release (18 640 images, 2251 patients) | AUROC 0.854 (FT, 5-fold CV on the sample) | No: only the public 300-image sample (200 images after cleaning) was available to us |

**Supplementary Table 11: Overlap audit between the pretraining pool and the evaluation datasets.** Before the audit, every image of the evaluation datasets (26,379 images, including images not used by any task) was held out, and 2,501 pool images in near-duplicate clusters that contained a held-out image, 200 looser near-duplicates of held-out images and 87 figures of 9 articles that reused evaluation images were removed from the pool (Methods). The audit then retrieved the five nearest pool images (DINOv2 ViT-S/14 features, cosine similarity) of every image of the evaluation datasets (images in several datasets counted once) and checked every pair with SIFT keypoint matching, RANSAC and normalised cross-correlation (NCC) of the aligned overlap; a pair with NCC $\geq 0.8$ was treated as a copy. Of the 795 pairs with enough keypoint matches for alignment, 4 had NCC $\geq 0.8$, 1 had NCC between 0.5 and 0.8 (a white-light and a blue-light photograph of the same eye from different source datasets, not a copy) and all others had NCC below 0.5; most pairs with many matches were concentric Placido rings or fixed device framing. The 4 copies (3 cropped figures of published articles matching MGD-1K images and 1 re-encoded web image matching a SUSTech-SYSU image) were confirmed visually and removed; two of them were the second and fifth neighbour, not the first. The median top-1 similarity to the pool (0.874) was lower than the median similarity of an evaluation image to its nearest training image of the same dataset (0.896). Similarity alone did not identify copies: a synthetic copy control (crops, rescaling, colour changes and JPEG compression of 500 evaluation images) had a 1st percentile of 0.717, below the similarity of most different eyes imaged with the same device, and the four confirmed copies had similarities of only 0.830–0.940. Audit sensitivity was measured with the same 500 synthetic copies (55–90% of the area, rescaled to 40–100%): a copy was counted as detected when it would have ranked among the five nearest pool images of its original and passed the keypoint and NCC check. Retrieval succeeded for 85.8%, the check for 98.6% and both for 84.8% of the copies (72.3% for crops keeping 55–65% of the area and 93.8% for crops keeping 75–90%); checking 50 instead of five neighbours would have raised it only to 90.8%. If the copies in the pool had been as hard to detect as the synthetic ones, about 0.7 copies would have remained undetected. The last column gives the pool images removed for the no-nearest-5 ablation (the 5% of the pool, 6,185 images, most similar to an evaluation image, cosine similarity $\geq 0.868$; Supplementary Table 8). Images, distinct image files audited per dataset (identical files counted once), so the numbers can differ slightly from those in Supplementary Tables 1 and 2.

| Evaluation dataset | Images | Pairs checked | Top-1 similarity, median (max) | Copies removed | Removed for no-nearest-5 |
| --- | ---: | ---: | :---: | ---: | ---: |
| Tear meniscus (multi-centre) | 3,421 | 17,105 | 0.860 (0.926) | 0 | 164 |
| SLID-E | 2,999 | 14,995 | 0.863 (0.933) | 0 | 709 |
| SLID | 2,617 | 13,085 | 0.897 (0.952) | 0 | 1,519 |
| SLP-VLD | 2,226 | 11,130 | 0.909 (0.957) | 0 | 1,240 |
| SDCTrans | 1,852 | 9,260 | 0.860 (0.951) | 0 | 770 |
| Multimodal keratitis | 1,365 | 6,831 | 0.867 (0.947) | 0 | 479 |
| MGD-1K | 1,083 | 5,457 | 0.864 (0.940) | 3 | 226 |
| SUSTech-SYSU | 712 | 3,569 | 0.838 (0.908) | 1 | 28 |
| Pterygium (Roboflow Universe) | 422 | 2,110 | 0.895 (0.934) | 0 | 198 |
| MCOA | 391 | 1,955 | 0.892 (0.942) | 0 | 185 |
| CatScreen (public sample) | 300 | 1,500 | 0.853 (0.938) | 0 | 139 |
| SLIT-Net | 266 | 1,330 | 0.865 (0.942) | 0 | 143 |
| In-house conjunctival photographs | 242 | 1,210 | 0.899 (0.944) | 0 | 145 |
| Eyes-defy-anemia | 218 | 1,090 | 0.852 (0.897) | 0 | 9 |
| In-house meibography | 177 | 886 | 0.866 (0.920) | 0 | 84 |
| OSSN (Roboflow Universe) | 148 | 740 | 0.899 (0.942) | 0 | 147 |
| All | 18,439 | 92,253 | 0.874 (0.957) | 4 | 6,185 |

**Supplementary Table 12: Pretraining settings.** Values of the training configuration files (`configs/dino_stageA.yaml`, `dino_stageB.yaml`); all runs on one NVIDIA L40S GPU with gradient accumulation to the global batch.

| Setting | Stage A | Stage B |
|---|---|---|
| Initialisation | DINOv3 ViT-B/16 (LVD-1689M) | stage A student, teacher and heads |
| Images | 123 703 (pool) | 71 255 (short side $\geq$ 384 pixels) |
| Epochs (iterations) | 100 (24 100) | 20 (11 120) |
| Global batch | 512 | 128 |
| Global crops (tokens) | 2, 128–256 | 2, 576–1024 |
| Local crops | 8 (scale 0.05–0.35) | 6 |
| Aspect-ratio buckets | 1:1, 4:3, 2:1 (three sizes each) | 1:1, 4:3, 2:1 (three sizes each) |
| Optimiser | AdamW | AdamW |
| Learning rate | $5 \times 10^{-4} \times \sqrt{512/1024}$, 5 warm-up epochs | $2 \times 10^{-4} \times \sqrt{128/1024}$, 1 warm-up epoch |
| Weight decay | $0.04 \rightarrow 0.2$ | 0.2 |
| Layer-wise lr decay | 0.9 | 0.9 |
| Drop path | 0.1 | 0.1 |
| Teacher momentum | $0.994 \rightarrow 1$ | $0.998 \rightarrow 1$ |
| Teacher temperature | $0.04 \rightarrow 0.07$ (10 epochs) | 0.07 |
| Losses | DINO 1, iBOT 1, KoLeo 0.1 | as stage A + Gram anchoring 1 |
| Prototypes | 16 384 (separate DINO and iBOT heads) | as stage A |
| iBOT masking | ratio 0.1–0.5, probability 0.5 | as stage A |
| Sampling | domain-balanced ($n^{-0.5}$), $\leq$ 32 frames per video | as stage A |
| Temporal positives | neighbouring frame (within 4 frames), $p = 0.5$ | as stage A |
| Frozen heads / backbone | backbone frozen in epoch 1 | none |

**Supplementary Table 13: Comparison models.** Image encoders evaluated with the same protocols and fine-tuning recipe; weights from the original releases (timm or the authors' repositories).

| Model | Architecture | Pretraining |
|---|---|---|
| Sup-IN21k | ViT-B/16 | supervised, ImageNet-21k $\rightarrow$ ImageNet-1k (AugReg) |
| MAE-IN1k | ViT-B/16 | masked autoencoding, ImageNet-1k |
| CLIP | ViT-B/16 | image–text contrastive (OpenAI) |
| DINOv2 | ViT-B/14, 4 registers | self-distillation, LVD-142M |
| DINOv3 | ViT-B/16, 4 registers | self-distillation, LVD-1689M (initialisation of OSDFM) |
| BiomedCLIP | ViT-B/16 | image–text contrastive, PMC-15M (image encoder) |
| VFM-slit / VFM-ext | ViT-B/16 | VisionFM slit-lamp / external-eye encoders (iBOT) |
| RETFound | ViT-L/16 | masked autoencoding, colour fundus photographs |
| OSPM | ViT-L/16 | masked autoencoding, ocular surface images |
| MAE-OSD | ViT-B/16 | MAE-IN1k continued on our pretraining pool (this study) |

**Supplementary Table 14: CLAIM 2024 checklist.** Checklist for Artificial Intelligence in Medical Imaging, 2024 update (Tejani et al., *Radiol. Artif. Intell.* 2024; 6: e240300). Location in the manuscript: M, Methods; R, Results; D, Discussion; S, this Supplementary Information.

| Item | Topic | Reported | Location and notes |
|---|---|---|---|
| **Title and abstract** | | | |
| 1 | AI methodology in title or abstract | Yes | Title and Abstract: self-supervised foundation model. |
| 2 | Structured summary | Yes | Abstract (data, protocols, main results); format follows the journal (unstructured, ≤150 words). |
| **Introduction** | | | |
| 3 | Background, intended use, current practice | Yes | Introduction: ocular surface imaging in practice, general-purpose and ophthalmic foundation models, intended use as a frozen or fine-tuned image encoder. |
| 4 | Aims, objectives, hypotheses | Yes | Introduction, last paragraph. Success criteria for the final model were fixed before testing (M, Model development and use of the test sets). |
| **Methods: study design** | | | |
| 5 | Prospective or retrospective | Yes | Retrospective use of existing public and in-house image sets (M, Pretraining data; Downstream benchmark); the reader study collected new readings of these retrospective images (M, Reader study). |
| 6 | Study goal | Yes | Model creation (self-supervised pretraining) and evaluation on 23 classification, regression and segmentation tasks; not a diagnostic device (M; D). |
| **Methods: data** | | | |
| 7 | Data sources | Yes | M, Pretraining data (sources, Fig. 1a); M, Downstream benchmark and Supplementary Tables 1–2 (16 datasets with references); in-house data in M, Ethics. |
| 8 | Inclusion and exclusion criteria | Yes | M, Pretraining data: photographic ocular surface and anterior segment images only; fundus, OCT, confocal, topography and specular microscopy excluded; images related to evaluation data excluded. |
| 9 | Data preprocessing | Yes | M, Pretraining data (Curation: de-duplication, relevance tiers, frame caps); M, Evaluation protocols (letterbox resizing, normalisation). |
| 10 | Selection of data subsets | Yes | M, Pretraining data (curation and exclusion of evaluation-related images, automated, with parameters); task definitions in M, Downstream benchmark. |
| 11 | De-identification | Yes | Public datasets as released; in-house images anonymised before analysis and not publicly released (M, Ethics; Data availability). |
| 12 | Missing data | Yes | Images without a usable reference mask removed (for example one meibography image with an empty gland mask); no imputation (M, Downstream benchmark). |
| 13 | Image acquisition protocol | Partly | Imaging domain of the pool (Fig. 1a; Supplementary Tables 1–2); acquisition protocols of public datasets as in the original publications. |
| **Methods: ground truth** | | | |
| 14 | Method to obtain the reference standard | Yes | Labels and masks of the public datasets as defined by their authors (Supplementary Tables 1–2, references); infectious keratitis: microbiological or clinical diagnosis as in the source study; in-house meibography: clinical grading (M, Downstream benchmark; Reader study). |
| 15 | Rationale for the reference standard | Yes | Standard of each source dataset; for the reader study, keratitis cases with an objective diagnosis were chosen (M, Reader study). |
| 16 | Source of annotations | Yes | Annotators of the original datasets; in-house masks by ophthalmologists of the collecting centre (M, Downstream benchmark). |
| 17 | Annotation of the test set | Yes | Same reference standard as training data; no re-annotation, except the correction of inverted palette masks in the in-house meibography sets (M, Downstream benchmark). |
| 18 | Inter- and intrarater variability | Partly | Reported where available from the source (MGD-1K meiboscore: two experts × three rounds); the reader study measures agreement between readers (M, Reader study). |
| **Methods: data partitions** | | | |
| 19 | Assignment to partitions | Yes | Official splits where available, otherwise five-fold cross-validation (M, Downstream benchmark; Supplementary Tables 1–2). |

| Item | Topic | Reported | Location and notes |
| --- | --- | --- | --- |
| 20 | Level at which partitions are disjoint | Yes | Patient level where identifiers exist, otherwise near-duplicate groups; pretraining pool disjoint from all evaluation images (M, Pretraining data; Downstream benchmark). |
| 21 | Intended sample size | No | No power calculation: test sets are those of the existing datasets; uncertainty is reported with cluster-bootstrap confidence intervals (M, Statistics and reproducibility). |
| **Methods: model** | | | |
| 22 | Detailed description of the model | Yes | M, Model and pretraining (ViT-B/16, heads, losses); Fig. 2; Supplementary Table 12. |
| 23 | Software libraries and packages | Yes | M, Implementation (PyTorch 2.6.0, timm 1.0.30); statistics libraries and versions in M, Statistics and reproducibility. |
| 24 | Initialisation of model parameters | Yes | DINOv3 ViT-B/16 weights; heads randomly initialised (M, Model and pretraining; Supplementary Table 12). |
| **Methods: training** | | | |
| 25 | Details of the training approach | Yes | Pretraining: M, Stage A, Stage B; Supplementary Table 12. Downstream: one recipe for all models (M, Evaluation protocols). |
| 26 | Method of selecting the final model | Yes | Fixed checkpoints (stage B epoch 20) and interpolation weight chosen on validation data only; test sets not used (M, Model development and use of the test sets; Supplementary Table 9). |
| 27 | Ensembling technique | NA | No ensembling. Weight interpolation produces a single model (M, Weight interpolation). |
| **Methods: evaluation** | | | |
| 28 | Metrics of model performance | Yes | AUROC, mean absolute error, Dice and further metrics (M, Evaluation protocols; Statistics and reproducibility). |
| 29 | Statistical significance and uncertainty | Yes | Cluster-bootstrap 95% confidence intervals, paired bootstrap tests with Holm correction, Friedman and Nemenyi tests (M, Statistics and reproducibility). |
| 30 | Robustness or sensitivity analysis | Yes | Image degradations (R, Robustness to image degradation; Fig. 5; Supplementary Fig. 3); label fractions (R, Label efficiency with limited training data); ablations (R, Effects of initialisation, data diversity and components; Supplementary Table 8). |
| 31 | Explainability or interpretability | Yes | Class-token attention and its enrichment in lesion masks, patch-feature PCA, feature-space analysis (M, Attention; Fig. 6; Supplementary Figs. 4–5). |
| 32 | Evaluation on internal data | Yes | Held-out test sets or cross-validation folds of every task (R; Supplementary Tables 3–5). |
| 33 | Testing on external data | Yes | External keratitis centre, Italy-to-India anaemia split, leave-one-centre-out tear meniscus, paediatric meibography cohort, MGD-1K to clinical cohort (R, Generalisation to external cohorts and clinical measurements; Fig. 7). |
| **Results: data** | | | |
| 34 | Clinical trial registration | NA | Not a clinical trial; the reader study is a case-reading study of retrospective images (M, Reader study). |
| 35 | Patients or examinations included and excluded | Yes | Pool size after curation (M, Pretraining data); images and patients per task (Supplementary Tables 1–2). |
| 36 | Demographic and clinical characteristics | Partly | Available only for some datasets (sex, age and country in Eyes-defy-anemia, corneal opacity, MGD-1K, SLP-VLD); subgroup results in Supplementary Fig. 7. Most public datasets do not release demographics (D, limitations). |
| **Results: model performance** | | | |
| 37 | Performance metrics with uncertainty | Yes | Figs. 3–8; Supplementary Tables 3–6; Supplementary Data 1. |
| 38 | Diagnostic performance and its precision | Yes | AUROC with 95% confidence intervals; calibration (Fig. 7; Supplementary Fig. 6); reader-study accuracy (R, Ophthalmologist performance with and without OSDFM). |
| 39 | Failure analysis | Yes | Tasks where OSDFM was not better or worse (R, Performance with frozen and fine-tuned backbones; anaemia in patients aged $\geq 60$ years), low sensitivity for fungal keratitis of all models (R, Ophthalmologist performance with and without OSDFM). |
| **Discussion** | | | |
| 40 | Study limitations | Yes | Discussion: single backbone size, splits without patient identifiers, overlap of augmentations and test degradations, fungal keratitis, reader-study design, provenance of web images. |

| Item | Topic | Reported | Location and notes |
|---|---|---|---|
| 41 | Implications for practice and intended use | Yes | Discussion; intended as a research encoder, not a medical device. |
| **Other information** | | | |
| 42 | Reference to full protocol or technical details | Yes | Methods (complete, as required by the journal); code repository (Code availability). |
| 43 | Availability of software, model and data | Yes | Code and processed splits at https://github.com/meiluzhu/OSDFM, weights at https://huggingface.co/lobsterzml/OSDFM (Code availability; Data availability). |
| 44 | Funding and role of funders | Yes | Acknowledgements (the funder had no role). |

# Supplementary References



\end{document}